\documentclass[letterpaper, 10pt, conference]{ieeeconf}
\IEEEoverridecommandlockouts
\usepackage{amsmath,amsfonts,amssymb}
\usepackage{array}
\usepackage{booktabs}
\usepackage{multirow}
\usepackage{cite}
\usepackage{graphicx}
\usepackage{stfloats}
\usepackage{tikz}
\usetikzlibrary{arrows.meta,positioning,fit,backgrounds,calc}
\usepackage{xcolor}
\usepackage{url}
\usepackage{pgfplots}
\pgfplotsset{compat=1.18}
\usepgfplotslibrary{fillbetween}

\newcommand{\rldata}{figures/data}
\definecolor{rlReach}{HTML}{0072B2}\definecolor{rlNeedle}{HTML}{E69F00}
\definecolor{rlPegPick}{HTML}{009E73}\definecolor{rlLiver}{HTML}{D55E00}
\pgfplotsset{
  rl/.style={width=0.6\columnwidth, height=3.6cm, scale only axis=false, grid=major, grid style={gray!20},
    tick label style={font=\scriptsize}, label style={font=\scriptsize}, title style={font=\scriptsize\bfseries},
    every axis plot/.append style={line width=0.9pt, mark=none}, unbounded coords=discard},
  discard if not/.style 2 args={x filter/.append code={%
    \edef\tempa{\thisrow{#1}}\edef\tempb{#2}\ifx\tempa\tempb\else\fi}},
  only/.style 2 args={x filter/.append code={
    \edef\tempa{\thisrow{sim}/\thisrow{task}}\edef\tempb{#1/#2}\ifx\tempa\tempb\else\fi}},
  samemachine/.style={rl, scale only axis, width=3.0cm, height=3.0cm, log basis x=2, xmin=0.7, xmax=24000,
    ymin=2, ymax=1.5e4, xtick={1,8,64,512,4096}, xticklabels={1,8,64,512,4k}, xlabel={Parallel worlds},
    title style={font=\scriptsize\bfseries}},
}

\newcommand{\rlcurve}[2]{
  \IfFileExists{\rldata/#1.csv}{%
    \addplot[draw=none, name path=lo#1, forget plot] table[x=minutes, y expr=100*\thisrow{success_min}, col sep=comma] {\rldata/#1.csv};
    \addplot[draw=none, name path=hi#1, forget plot] table[x=minutes, y expr=100*\thisrow{success_max}, col sep=comma] {\rldata/#1.csv};
    \addplot[#2!30, forget plot] fill between[of=lo#1 and hi#1];
    \addplot[#2] table[x=minutes, y expr=100*\thisrow{success}, col sep=comma] {\rldata/#1.csv};}{}}

\definecolor{teaC}{HTML}{2F6DB5}\definecolor{teaD}{HTML}{D9822B}
\newlength{\tu}\newlength{\tg}
\newcommand{\ttile}[4]{
  \begin{tikzpicture}[baseline=(t.north)]
  \node[inner sep=0, anchor=north west] (t) at (0,0) {\includegraphics[width=\dimexpr#1\tu+#1\tg-\tg\relax, height=\tu]{figures/teaser/#3.jpg}};
  \fill[#2] (t.north west) rectangle ([yshift=-0.55mm]t.north east);
  \node[anchor=north west, text=white, inner sep=0.5pt,
    font=\sffamily\bfseries\fontsize{5.5}{6}\selectfont] at ([xshift=0.6mm, yshift=-1.0mm]t.north west) {(#4)};
  \end{tikzpicture}}
\newcommand{\ttilel}[3]{
  \begin{tikzpicture}[baseline=(t.north)]
  \node[inner sep=0, anchor=north west] (t) at (0,0) {\includegraphics[width=\tu, height=\tu]{figures/teaser/#2.jpg}};
  \fill[#1] (t.north west) rectangle ([yshift=-0.55mm]t.north east);
  \node[anchor=north west, fill=#1, text=white, inner sep=1.2pt, rounded corners=0.8pt,
    font=\sffamily\bfseries\fontsize{5.5}{6}\selectfont] at ([xshift=0.6mm, yshift=-1.0mm]t.north west) {#3};
  \end{tikzpicture}}
\newcommand{\tbig}[3]{
  \smash{\begin{tikzpicture}[baseline=(t.north)]
  \node[inner sep=0, anchor=north west] (t) at (0,0) {\includegraphics[width=\dimexpr1.5\tu+0.5\tg\relax, height=\dimexpr2\tu+\tg\relax]{figures/teaser/#2.jpg}};
  \fill[#1] (t.north west) rectangle ([yshift=-0.55mm]t.north east);
  \node[anchor=north west, fill=#1, text=white, inner sep=1.2pt, rounded corners=0.8pt,
    font=\sffamily\bfseries\fontsize{6.5}{7}\selectfont] at ([xshift=0.8mm, yshift=-1.3mm]t.north west) {#3};
  \end{tikzpicture}}}
\newcommand{\trobot}[3]{
  \begin{tikzpicture}[baseline=(t.north)]
  \node[inner sep=0, anchor=north west] (t) at (0,0) {\includegraphics[width=\dimexpr2\tu+\tg\relax, height=\tu]{figures/teaser/#2.jpg}};
  \fill[#1] (t.north west) rectangle ([yshift=-0.55mm]t.north east);
  \node[anchor=north west, fill=#1, text=white, inner sep=1.2pt, rounded corners=0.8pt,
    font=\sffamily\bfseries\fontsize{6.5}{7}\selectfont] at ([xshift=0.8mm, yshift=-1.3mm]t.north west) {#3};
  \end{tikzpicture}}
\makeatletter
\let\teaser@maketitle\@maketitle
\renewcommand{\@maketitle}{\teaser@maketitle\par\vspace{1mm}%
  \setlength{\tu}{\dimexpr(\textwidth-7\tg-1mm)/8\relax}%
  \noindent\begin{minipage}{\textwidth}\def\@captype{figure}\centering
  \tbig{teaC}{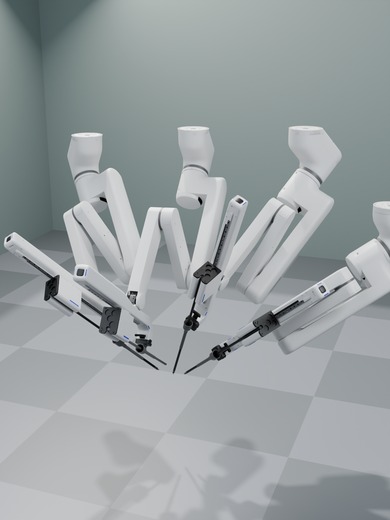}{CSR C1000}\hspace{\tg}%
  \tbig{teaC}{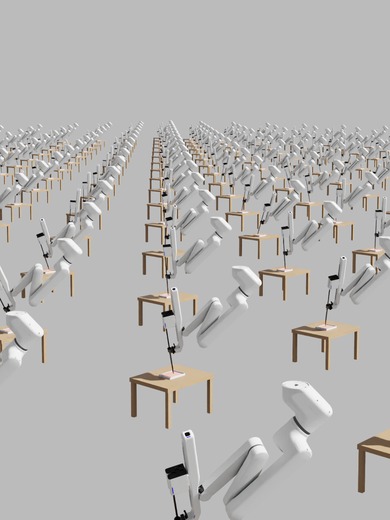}{Parallel worlds}\hspace{\tg}%
  \ttile1{teaC}{shunt_insertion}{1}\hspace{\tg}%
  \ttile1{teaC}{needle_threading}{2}\hspace{\tg}%
  \ttile1{teaC}{needle_handover}{3}\hspace{\tg}%
  \ttile1{teaC}{peg_transfer}{4}\hspace{\tg}%
  \ttile1{teaC}{needle_insertion_pork}{5}\\[\tg]
  \hspace*{\dimexpr3\tu+3\tg\relax}%
  \ttile1{teaC}{needle_driving}{6}\hspace{\tg}%
  \ttile1{teaC}{gauze_pick}{7}\hspace{\tg}%
  \ttile1{teaC}{tissue_retraction}{8}\hspace{\tg}%
  \ttile1{teaC}{lung_retraction}{9}\hspace{\tg}%
  \ttile1{teaC}{liver_touch}{10}\\[\tg]
  \trobot{teaD}{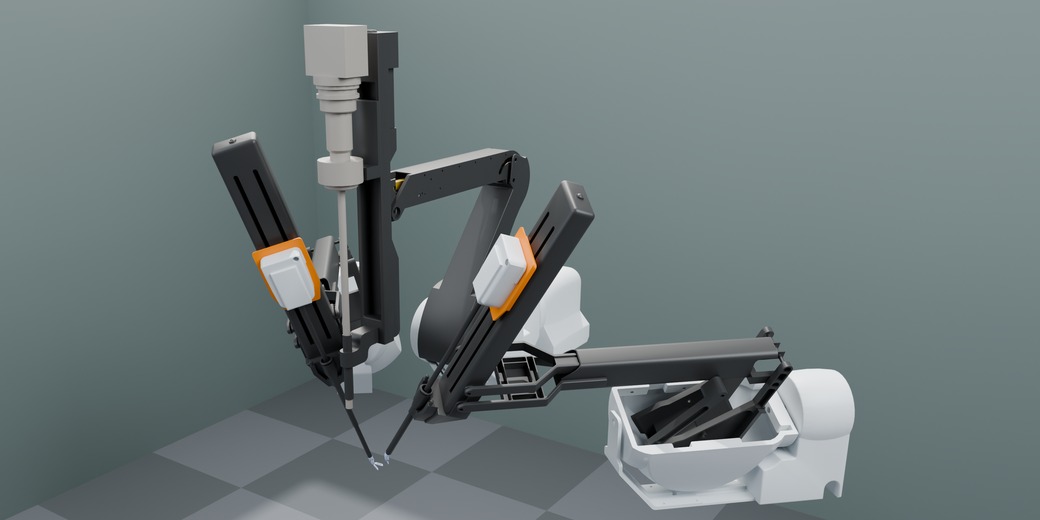}{dVRK}\hspace{\tg}%
  \ttilel{teaD}{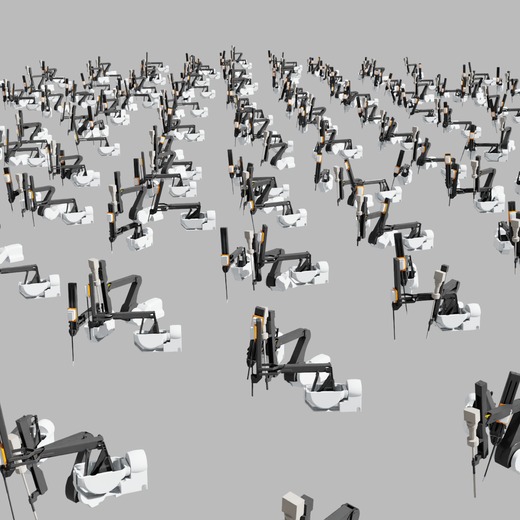}{Parallel worlds}\hspace{\tg}%
  \ttile1{teaD}{dvrk_needle_pick}{11}\hspace{\tg}%
  \ttile1{teaD}{dvrk_needle_handover}{12}\hspace{\tg}%
  \ttile1{teaD}{dvrk_peg_transfer}{13}\hspace{\tg}%
  \ttile1{teaD}{dvrk_vessel_grasp}{14}\hspace{\tg}%
  \ttile1{teaD}{dvrk_gauze_fold}{15}
  \vspace{-1mm}
  \caption{Task examples in \ours{}. \textcolor{teaC}{\textbf{CSR C1000}}: (1)~shunt insertion, (2)~needle threading, (3)~needle handover on the liver, (4)~peg transfer, (5)~needle insertion into MLS-MPM pork, (6)~needle driving, (7)~gauze pick in blood, (8)~tissue retraction, (9)~lung retraction, (10)~liver touch. (Phantom model adapted from~\cite{yu2024orbit}). Bottom row, \textcolor{teaD}{\textbf{dVRK}}: (11)~needle pick, (12)~needle handover, (13)~peg transfer, (14)~ vessel grasp, (15)~gauze fold.}
  \label{fig:teaser}
  \end{minipage}\vspace{2mm}}
\makeatother

\newcommand{\yes}{\checkmark}
\newcommand{\no}{--}
\newcommand{\half}{$\circ$}
\newcommand{\ours}{SurgForge}

\definecolor{archA}{HTML}{9DBCE3}\definecolor{archB}{HTML}{F5BE96}\definecolor{archC}{HTML}{9ED2B4}
\definecolor{archD}{HTML}{C3B4E0}\definecolor{archE}{HTML}{B4BCC6}\definecolor{archInk}{HTML}{39424E}
\newcommand{\archimg}[5]{
  \node[inner sep=0, anchor=north west] (img) at (#1,#2) {\includegraphics[width=#3mm]{figures/arch/#4.jpg}};
  \node[tag] at (img.south west) {#5};}
\newcommand{\archimgc}[5]{
  \node[inner sep=0, anchor=north west] (img) at (#1,#2) {\includegraphics[width=#3mm, trim=0 96 0 0, clip]{figures/arch/#4.jpg}};
  \node[tag] at (img.south west) {#5};}
\newcommand{\archpanel}[7]{
  \fill[draw=#5, fill=#5!14, rounded corners=2pt, line width=0.6pt] (#1,#2) rectangle ++(#3,-#4);
  \fill[#5, rounded corners=2pt] (#1,#2) rectangle ++(#3,-5);
  \fill[#5] (#1,#2-2.5) rectangle ++(#3,-2.5);
  \node[circle, fill=white, inner sep=0, minimum size=3.4mm, text=archInk, font=\sffamily\scriptsize\bfseries] at (#1+2.8,#2-2.5) {#6};
  \node[anchor=west, text=archInk, font=\sffamily\footnotesize\bfseries] at (#1+5,#2-2.5) {#7};}
\newcommand{\archchip}[4][chip]{
  \node[draw=#3, fill=white, text=archInk, rounded corners=1pt, inner sep=0.8pt, minimum height=3mm, anchor=west, font=\sffamily\fontsize{5}{5.5}\selectfont] (#1) at (#2) {#4};}
\newcommand{\archchipc}[3]{
  \node[draw=#2, fill=white, text=archInk, rounded corners=1pt, inner sep=0.8pt, minimum height=3mm, font=\sffamily\fontsize{5}{5.5}\selectfont] at (#1) {#3};}
\newcommand{\archchain}[2]{
  \node[inner sep=0] at (#1) {\begin{tikzpicture}[x=1mm, y=1mm]#2\end{tikzpicture}};}
\newcommand{\archbullets}[3]{
  \node[anchor=north west, inner sep=0, text width=#2mm, align=left, text=archInk, font=\sffamily\fontsize{5.2}{6.2}\selectfont] at (#1) {\hyphenpenalty=10000\exhyphenpenalty=10000 #3\par};}
\newcommand{\architem}[1]{\par\hangindent=1.6mm\hangafter=1\noindent\makebox[1.6mm][l]{\textbullet}#1}
\newcommand{\archsector}[4]{
  \fill[#2, draw=white, line width=1pt] ($(C)+(#1+36:\Rout)$) arc[start angle=#1+36, end angle=#1-36, radius=\Rout]
    -- ($(C)+(#1-36:\Rin)$) arc[start angle=#1-36, end angle=#1+36, radius=\Rin] -- cycle;
  \node[text=archInk, align=center, font=\sffamily\bfseries\fontsize{5.6}{6.4}\selectfont] at ($(C)+(#1:0.5*\Rout+0.5*\Rin)$) {\large #3\\#4};}

\definecolor{forgeA}{HTML}{E8A33A}\definecolor{forgeB}{HTML}{C8361E}
\newcommand{\surgforgeicon}{%
  \begin{tikzpicture}[x=1em,y=1em, line cap=round, line join=round]
    \coordinate (T) at (0.65,0.1);
    \fill[teaC!12] (0,0.2) .. controls (0.3,0.4) and (1.0,0.4) .. (1.3,0.2) -- (1.3,0) -- (0,0) -- cycle;
    \draw[teaC!45, line width=0.5pt] (0,0.2) .. controls (0.3,0.4) and (1.0,0.4) .. (1.3,0.2);
    \fill[teaC!80!black, rounded corners=0.5pt] (0.08,1.0) rectangle (1.22,1.1);
    \foreach \x/\dx in {0.2/-0.14, 0.5/-0.06, 0.8/0.06, 1.1/0.14} {
      \coordinate (E) at (\x+\dx,0.7);
      \draw[teaC, line width=1.1pt] (\x,1.0) -- (E);
      \draw[teaC!80!black, line width=0.7pt] (E) -- ($(E)!0.88!(T)$);
      \fill[white, draw=teaC, line width=0.4pt] (E) circle (0.055);}
    \fill[forgeB] (T) +(0,0.13) -- +(0.03,0.03) -- +(0.13,0) -- +(0.03,-0.03) -- +(0,-0.13) -- +(-0.03,-0.03)
      -- +(-0.13,0) -- +(-0.03,0.03) -- cycle;
    \fill[forgeA] (T) circle (0.035);
  \end{tikzpicture}}
\newcommand{\surgforgename}{%
  \textcolor{teaC}{Surg}\textcolor{forgeA}{F}\textcolor{forgeA!75!forgeB}{o}\textcolor{forgeA!50!forgeB}{r}\textcolor{forgeA!25!forgeB}{g}\textcolor{forgeB}{e}}

\title{\LARGE\bfseries SurgForge: A Multi-Physics Simulation and Synthetic Data Platform for Surgical Robot Learning}

\author{
Yunxi Tang$^{1,2}$, Shutao Zhang$^{1,2}$, Zixing Jiang$^{1}$, Yiguo Fan$^{1}$,\\ Patrick Chau$^{2}$, Lin Zhang$^{3}$, Kwok Wai Samuel Au$^{1,2,3}$, and Xiangyu Chu$^{1,2}$%
\thanks{
This work was supported in part by the Multi-scale Medical Robotics Center, AIR@InnoHK, and in part by Cornerstone Robotics, Hong Kong.
}
\thanks{
$1$: Department of Mechanical and Automation Engineering, The Chinese University of Hong Kong, Hong Kong. $2$: Multi-scale Medical Robotics Center, Hong Kong. $3$: Cornerstone Robotics, Hong Kong.
}
}

\begin{document}

\maketitle
\thispagestyle{empty}
\pagestyle{empty}

\begin{abstract}
Autonomous surgical robotics has made significant progress in both ex vivo and in vivo settings. However, real-world surgical interaction data, particularly synchronized robot states, actions, and visual observations, remain scarce. Simulation is therefore essential for scalable data generation, policy development, and systematic evaluation. Yet, existing platforms are often tied to specific physics solvers or renderings, limiting their extensibility across robotic systems and learning workflows. 
To address these challenges, we present \textit{\ours}, a GPU-accelerated simulation platform for surgical robot learning that integrates simulation and synthetic-data generation within an extensible infrastructure built on the Newton physics engine.
Unlike task-specific surgical simulators, \textit{\ours} provides a unified platform that integrates multiple physics solvers to support diverse surgical robotic systems and deformable tissue models. \textit{\ours} supports both interactive simulation and large-scale parallel rollouts, while decoupling visual rendering from physics to enable diverse, annotated datasets to be generated from reusable interaction trajectories. \textit{\ours} currently provides over 20 tasks, primarily developed for the commercial Sentire Surgical System (C1000) developed by Cornerstone Robotics (CSR), with additional support for the open-source da Vinci Research Kit (dVRK). 
{Together, these capabilities provide a common foundation for simulation, data generation, and policy development. Experiments demonstrate support for reinforcement learning, imitation learning, and agentic research like code-as-polices, alongside sim-to-real transfer of visuomotor policies.}
\end{abstract}

\section{Introduction}
\label{sec:intro}
Recent advances in autonomous laparoscopic surgical robotics have demonstrated promising capabilities in ex vivo and in vivo settings~\cite{long2025surgical,kim2025srt,haworth2026suturebot}. As learning-based approaches continue to advance, their development increasingly requires large-scale interaction data covering diverse physical behaviors and visual conditions. However, collecting real-world surgical robot data remains challenging, particularly synchronized robot states and visual observations~\cite{nelson2026open}. Simulation thus plays a dual role: it generates physically grounded synthetic experiences at scale and provides controlled, reproducible environments for policy development and evaluation.

Several simulation platforms have been developed to support surgical robotics research. SOFA~\cite{faure2012sofa} and LapGym~\cite{scheikl2023lapgym} provide finite-element-based tissue simulation, primarily targeting CPU execution. AMBF~\cite{munawar2019ambf} focuses on real-time dynamics and haptic interaction. SurRoL~\cite{surol} enables reinforcement learning for the dVRK using PyBullet. Surgical Gym~\cite{schmidgall2023surgicalgym} and ORBIT-Surgical~\cite{yu2024orbit} extend surgical robot learning to GPU-accelerated physics simulation. Despite these advances, existing platforms still leave several infrastructure gaps.
Integrating articulated robots with heterogeneous deformable objects in GPU-parallel environments remains challenging. Moreover, supporting diverse visual data generation requires flexible integration of rendering backends with different capabilities and levels of visual fidelity. These limitations motivate a unified and extensible infrastructure that combines multi-physics simulation, scalable interaction generation, and flexible synthetic data generation.

We present \textbf{\ours{}} (Fig.~\ref{fig:overview}), a GPU-accelerated simulation and synthetic-data infrastructure for surgical robotics. It is built on Newton~\cite{newtonphysics}, an open-source physics engine based on NVIDIA Warp and OpenUSD. Leveraging Newton's shared model representation and solver extensibility, SurgForge integrates MuJoCo-Warp for articulated rigid-body dynamics, Newton's native vertex block descent (VBD) solver for thin-tissue simulation, and a custom moving-least-squares material point method (MLS-MPM) solver for volumetric tissue. This architecture brings heterogeneous physical models into a unified simulation workflow, supporting both interactive execution and large-scale parallel rollouts. Beyond physics simulation, SurgForge decouples visual rendering from physical execution, allowing trajectories to be re-rendered for diverse data synthesis. SurgForge provides over $20$ tasks across two surgical robotic systems. Our main contributions are:
\begin{itemize}
    \item \textbf{Multi-physics simulation:} We integrate articulated robotic systems, rigid objects, and multiple deformable object models within a shared GPU simulation environment, supporting heterogeneous physical interactions in surgical manipulation tasks.

    \item \textbf{Scalable parallel simulation and learning:} We provide a unified scene definition for both interactive simulation and large-scale GPU-parallel simulation, supporting policy training and evaluation across randomized environments.

    \item \textbf{Reusable synthetic data generation:} We decouple visual rendering from physical simulation, enabling trajectories to be re-rendered under diverse visual conditions to generate annotated datasets without re-simulation.
\end{itemize}

\begin{table*}[t]
\centering
\caption{Comparison with surgical robot simulators.}
\label{tab:comparison}
\footnotesize
\setlength{\tabcolsep}{3.6pt}
\begin{tabular}{llcccccccccc}
\toprule
& & & \multicolumn{4}{c}{\textbf{Physics}} & \multicolumn{2}{c}{\textbf{Learning}} & \multicolumn{3}{c}{\textbf{Perception \& Data}} \\
\cmidrule(lr){4-7}\cmidrule(lr){8-9}\cmidrule(lr){10-12}
& \textbf{Engine} & \textbf{Rendering} & Mesh- & Particle- & Plug-in & GPU & GPU & IL / & Stereo, & Re- & Standard \\
& & & based & based & solvers & parallel & RL & VLA & depth, seg. & render & dataset \\
\midrule
SOFA~\cite{faure2012sofa} & SOFA & OpenGL & \yes & \half & \yes & \half & \no & \no & \no & \no & \no \\
AMBF~\cite{munawar2019ambf} & Bullet & OpenGL & \yes & \no & \half & \no & \no & \no & \half & \no & \no \\
SurRoL~\cite{surol} & PyBullet & OpenGL & \no & \no & \no & \no & \no & \half & \half & \no & \no \\
LapGym~\cite{scheikl2023lapgym} & SOFA & OpenGL & \yes & \no & \half & \no & \no & \half & \half & \no & \no \\
Surgical Gym~\cite{schmidgall2023surgicalgym} & Isaac Gym & Isaac Gym & \no & \no & \no & \yes & \yes & \no & \no & \no & \no \\
ORBIT-Surgical~\cite{yu2024orbit} & Isaac Sim & RTX & \yes & \half & \no & \yes & \yes & \yes & \yes & \half & \half \\
\midrule
\textbf{\ours{}} & \textbf{Newton} & \textbf{OpenGL/Blender/ovrtx} & \yes & \yes & \yes & \yes & \yes & \yes & \yes & \yes & \yes \\
\bottomrule
\multicolumn{12}{@{}p{\textwidth}@{}}{\scriptsize (\yes{} SUPPORTED, \half{} PARTIAL, \no{} NOT REPORTED). DEFORMABLES: MESH-BASED (FEM, MASS--SPRING, VBD) AND PARTICLE-BASED (MPM, SPH).} \\
\end{tabular}
\end{table*}

\section{Related Work}

\textbf{Surgical Simulation Frameworks.}
SOFA~\cite{faure2012sofa} is a widely used framework for biomechanical simulation and provides the foundation for LapGym~\cite{scheikl2023lapgym}, which extends finite-element-based tissue, rope, and cloth simulation to reinforcement learning. AMBF~\cite{munawar2019ambf} provides multibody dynamics with haptic and ROS interfaces for the dVRK, while SurgicAI~\cite{wu2024surgicai} builds on AMBF to benchmark learning methods on decomposed suturing tasks. SurRoL~\cite{surol} introduced a suite of dVRK reinforcement learning tasks in PyBullet and demonstrated transfer to the physical robot. Subsequent platforms have increasingly emphasized GPU-accelerated learning: Surgical Gym~\cite{schmidgall2023surgicalgym} brought dVRK reinforcement learning to IsaacGym, while ORBIT-Surgical~\cite{yu2024orbit}, built on IsaacLab~\cite{mittal2025isaac}, integrates GPU-based reinforcement learning, imitation learning, and RTX rendering for the dVRK and STAR, with sim-to-real validation on the dVRK. SuFIA-BC~\cite{moghani2025sufiabc} extends this ecosystem with demonstration generation.

\textbf{Learning for Surgical Robotics.}
Learning-based methods have increasingly been explored for surgical manipulation, spanning imitation learning, reinforcement learning, and vision-language-action (VLA) policies. Action Chunking with Transformers (ACT)~\cite{zhao2023act} and diffusion policies~\cite{chi2023diffusionpolicy} have been applied to surgical tasks~\cite{kim2024srt}, while VLA models extend this paradigm toward language-conditioned and vision-based robot control. Their development relies on diverse interaction data and standardized interfaces, with datasets and tools  facilitating policy training and evaluation. However, recent benchmarks such as SurgVLA-Bench~\cite{sun2026surgvlabench} reveal substantial challenges in adapting general-purpose VLAs to surgical manipulation. Beyond interaction coverage, visual diversity is essential for improving policy generalization across simulation and real-world environments. Domain randomization~\cite{tobin2017dr} and Gaussian splatting~\cite{kerbl2023gaussiansplatting,huang2024twodgs} provide complementary approaches to addressing visual domain gaps, as explored in SplatSim~\cite{splatsim} and SimEndoGS~\cite{simendogs}, which incorporates physics into Gaussian representations.

\textbf{Comparative Analysis and Positioning.}
ORBIT-Surgical is the closest prior work to SurgForge in terms of GPU-accelerated surgical simulation and learning (Table~\ref{tab:comparison}). However, the platforms differ in their physics architectures and data-generation workflows. ORBIT-Surgical builds on IsaacLab and PhysX, whereas SurgForge leverages Newton's extensible multi-solver architecture to integrate MuJoCo Warp, VBD, and a custom MLS-MPM solver. In particular, SurgForge uses MuJoCo-Warp for articulated rigid-body dynamics and contact-rich interactions, which we find beneficial for stable grasping and manipulation of small surgical objects, such as needles. The framework also supports switching between CPU-based single-world and GPU-parallel execution without model conversion. Furthermore, SurgForge decouples physics simulation from visual rendering, allowing stored trajectories to be re-rendered through multiple backends at different levels of visual fidelity. Our real-world experiment evaluates transfer of a policy trained on rendered simulation data.

\section{The \ours{} Platform}

\begin{figure*}[t]
\centering
\resizebox{\textwidth}{!}{%
\begin{tikzpicture}[x=1mm, y=1mm,
  tag/.style={anchor=south west, fill=black, fill opacity=0.6, text opacity=1, text=white, inner sep=0.7pt, font=\sffamily\fontsize{4.6}{5}\selectfont},
  note/.style={align=center, font=\sffamily\fontsize{5.4}{6.3}\selectfont},
  flow/.style={-{Latex[length=1.8mm]}, line width=1pt, archE!80!black},
  back/.style={-{Latex[length=1.8mm]}, line width=0.9pt, dashed, archD!75!black},
]
\coordinate (C) at (89,-48.5);
\def\Rout{19}\def\Rin{9}
\archsector{-126}{archA}{1}{Scenes}
\archsector{162}{archB}{2}{Physics}
\archsector{90}{archC}{3}{Tasks}
\archsector{18}{archD}{4}{Render}
\archsector{-54}{archE}{5}{Data}
\fill[white] (C) circle (\Rin-0.6);
\node[align=center, font=\sffamily] at (C) {\scalebox{1.15}{\small\surgforgeicon}\\[0.2mm]\textbf{\footnotesize \surgforgename}\\[-0.6mm]{\scalebox{0.72}{\fontsize{5}{6}\selectfont Newton $\cdot$ MuJoCo Warp}}};
\foreach \a/\b in {220/176, 148/104, 76/32, 4/-40}
  \draw[flow] ($(C)+(\a:\Rout+1.8)$) arc[start angle=\a, end angle=\b, radius=\Rout+1.8];
\draw[back] ($(C)+(-54:\Rout)$) -- ($(C)+(-54:\Rout+4)$) arc[start angle=-54, end angle=82, radius=\Rout+4] -- ($(C)+(82:\Rout+0.3)$);

\archpanel{0}{-44}{58}{25}{archA}{1}{Robots \& Scenes}
\archimg{2.2}{-50.5}{17.3}{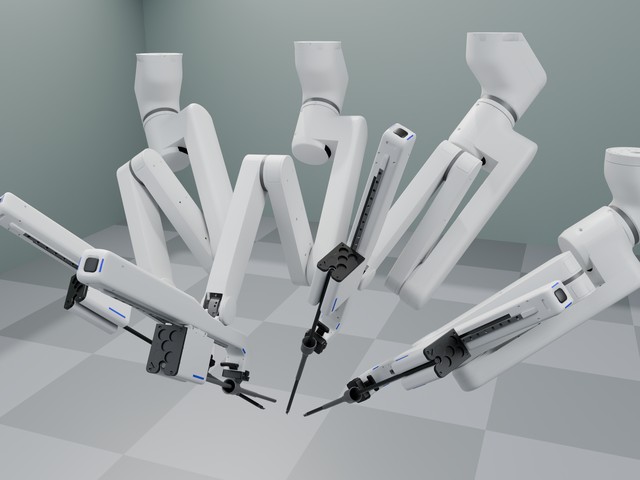}{C1000}
\archimg{20.35}{-50.5}{17.3}{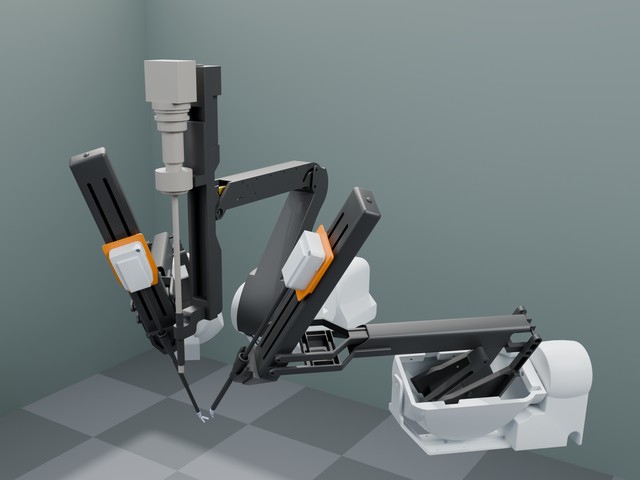}{dVRK}
\archimg{38.5}{-50.5}{17.3}{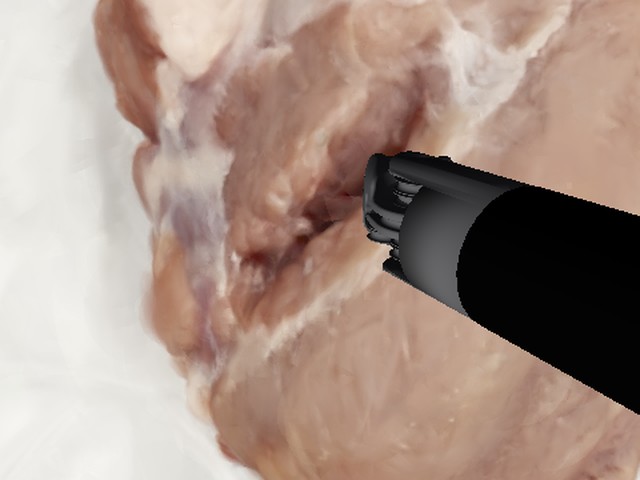}{2DGS tissue}
\archchain{29,-66}{%
  \archchip[c1]{0,0}{archA}{xacro}\archchip[c2]{$(c1.east)+(3.5,0)$}{archA}{URDF}
  \archchip[c3]{$(c2.east)+(3.5,0)$}{archA}{MJCF}\archchip[c4]{$(c3.east)+(3.5,0)$}{archA}{Newton model}
  \foreach \a/\b in {c1/c2, c2/c3, c3/c4} \draw[-{Latex[length=1mm]}, archInk!70] (\a) -- (\b);}

\archpanel{0}{0}{58}{40}{archB}{2}{Multi-Physics}
\archimgc{2.75}{-6.5}{25.5}{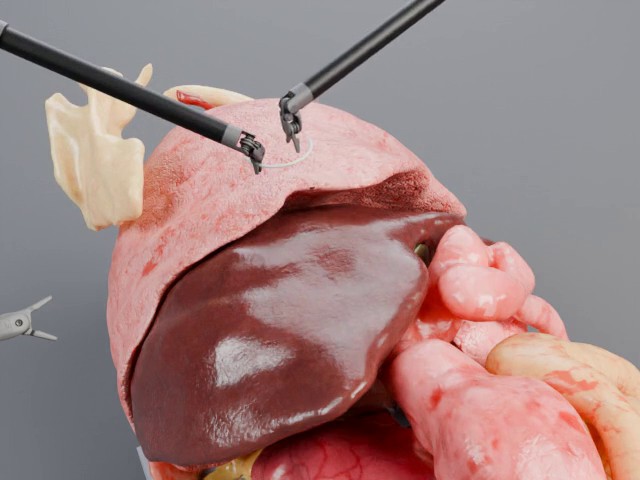}{MuJoCo Warp}
\archimgc{29.75}{-6.5}{25.5}{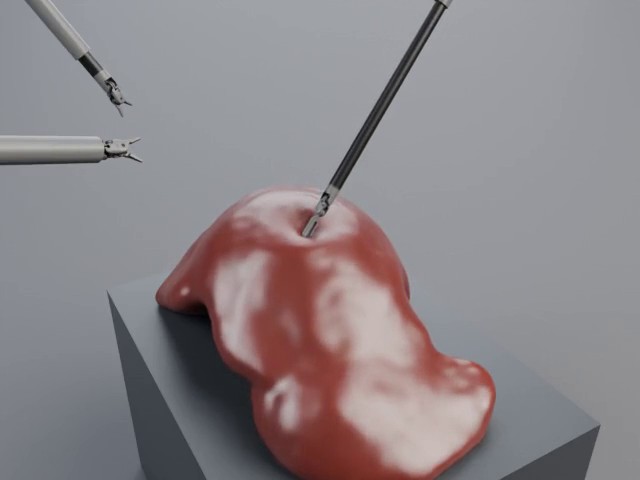}{MLS-MPM}
\archimgc{2.75}{-23.3}{25.5}{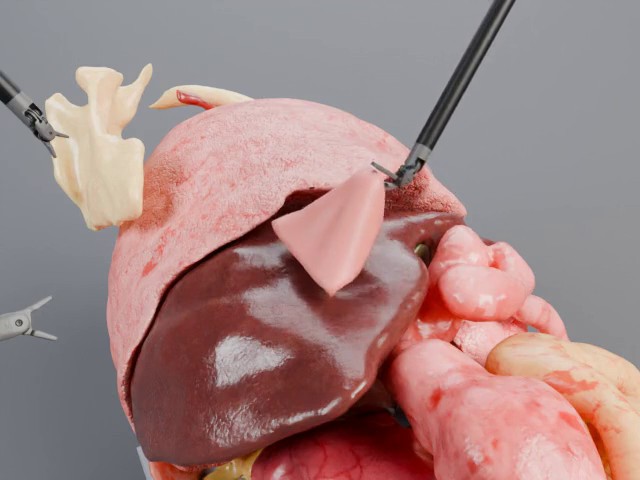}{VBD}
\archimgc{29.75}{-23.3}{25.5}{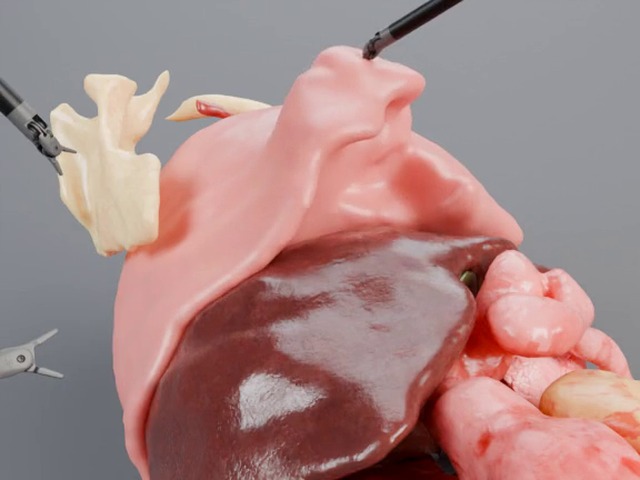}{MPM + rigid}

\archpanel{62}{0}{54}{24}{archC}{3}{Tasks \& Learning}
\archimg{63.4}{-6.5}{16.4}{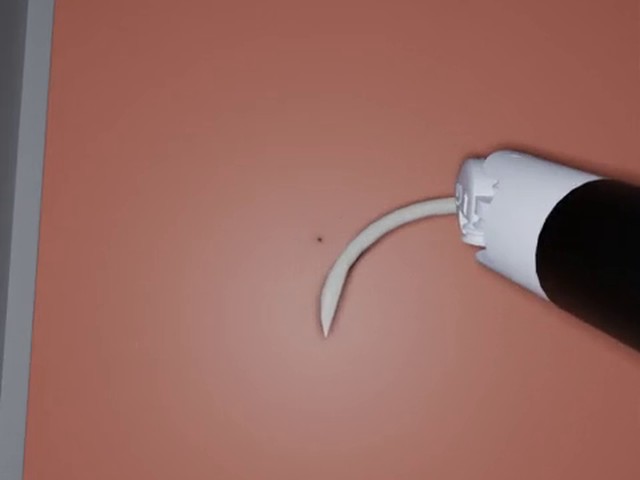}{needle pick}
\archimg{81.3}{-6.5}{16.4}{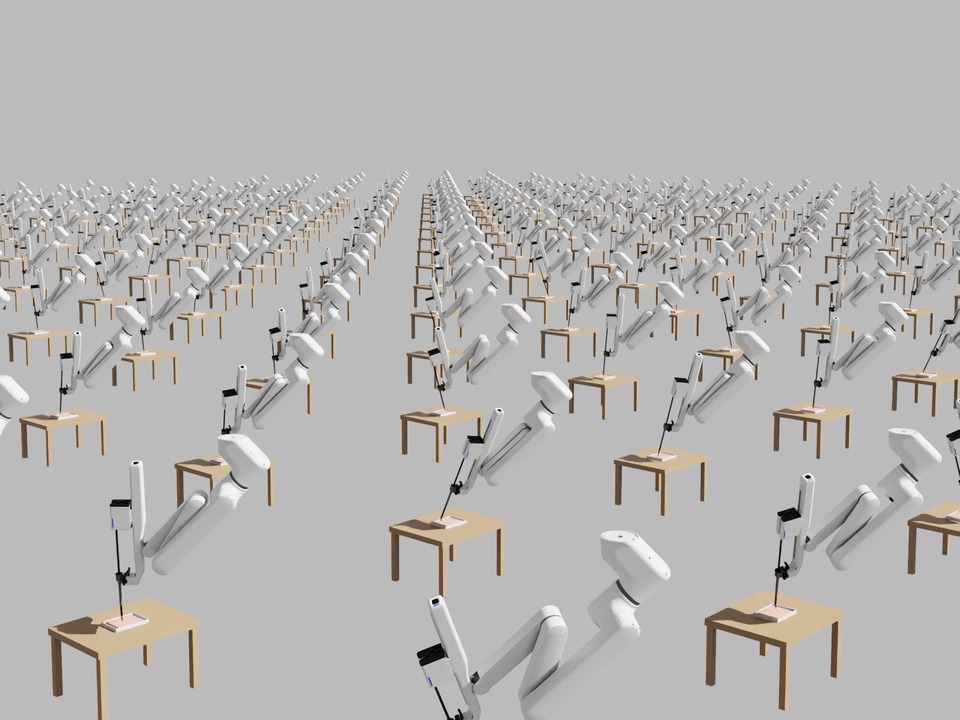}{parallel worlds}
\archimg{99.2}{-6.5}{16.4}{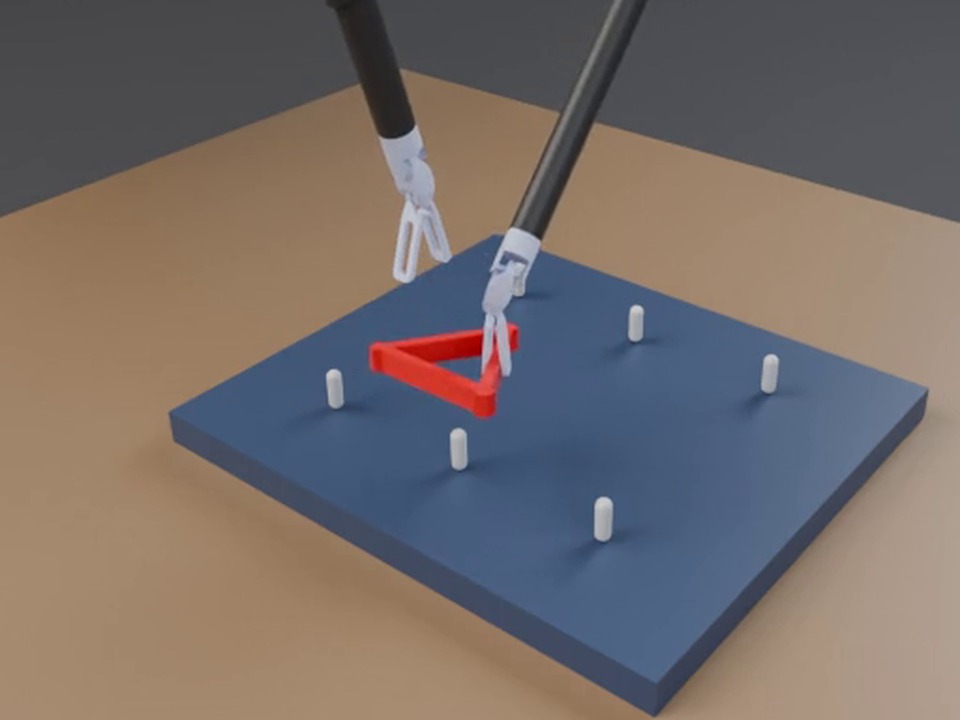}{dVRK peg transfer}
\archchipc{71.6,-21}{archC}{scripted IK}\archchipc{89.5,-21}{archC}{parallel RL}\archchipc{107.4,-21}{archC}{VLA}

\archpanel{124}{0}{58}{40}{archD}{4}{Stereo Endoscope}
\archimg{134}{-6.5}{38}{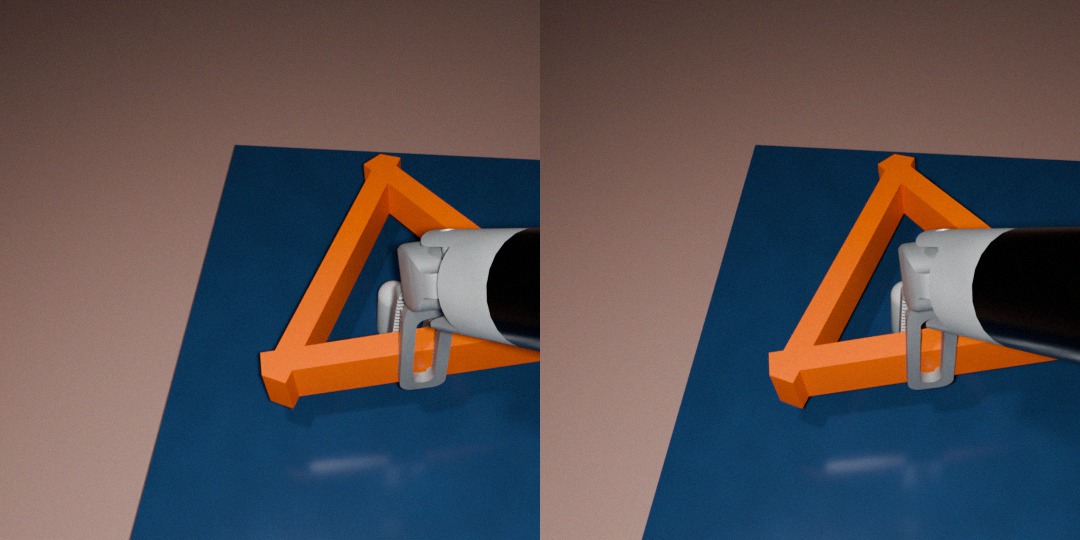}{left}
\node[tag] at ($(img.south)$) {right};
\archimg{127.5}{-27}{16}{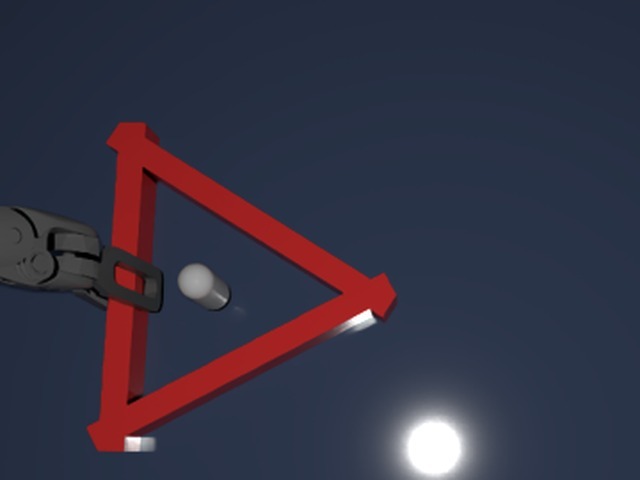}{ovrtx}
\archimg{145}{-27}{16}{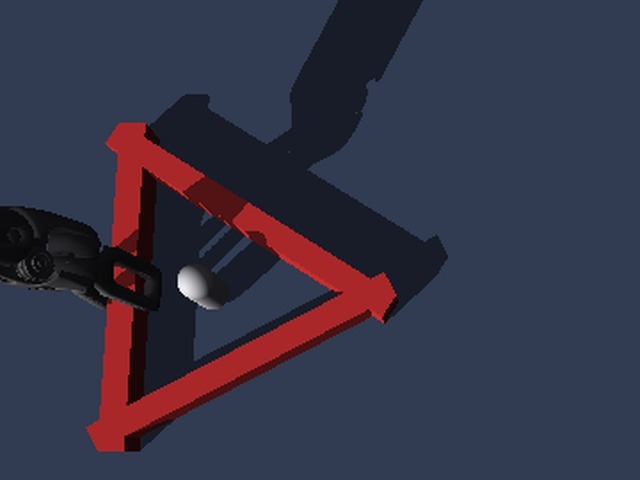}{Newton}
\archimg{162.5}{-27}{16}{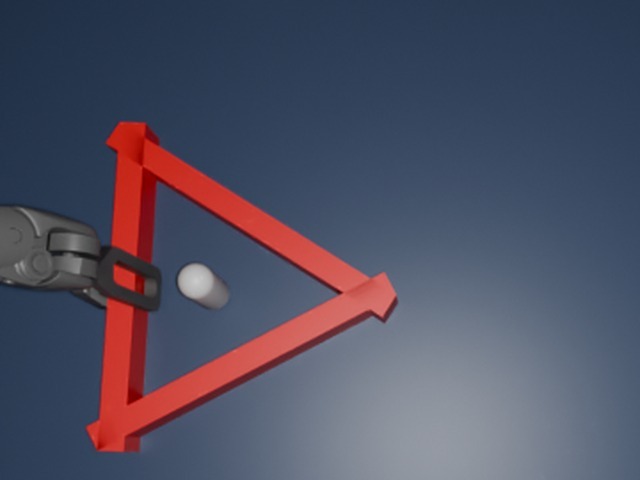}{Cycles}

\archpanel{124}{-44}{58}{25}{archE}{5}{Datasets}
\archimg{125.5}{-51}{12.5}{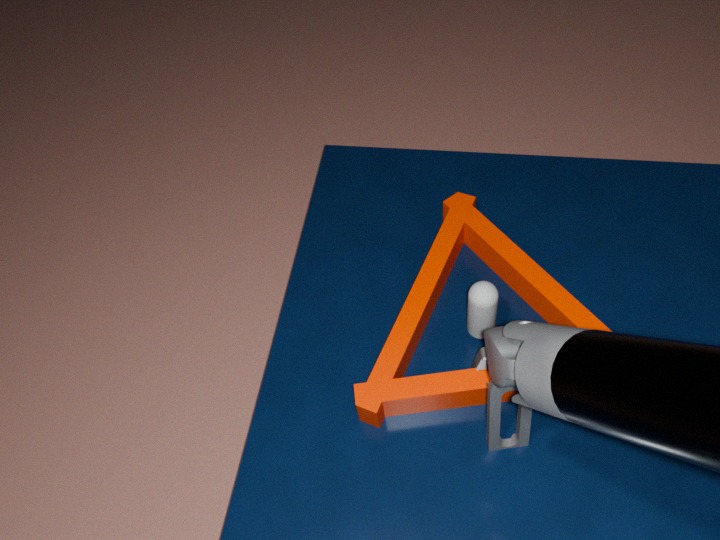}{stereo RGB}
\archimg{138.6}{-51}{12.5}{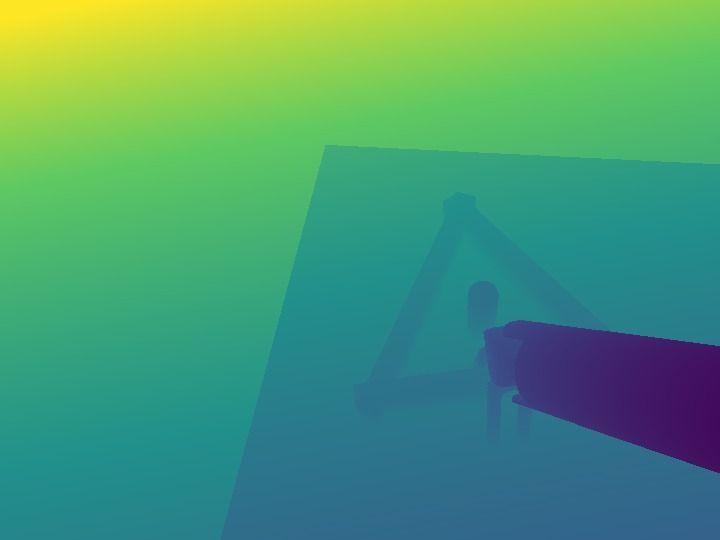}{depth}
\archimg{151.7}{-51}{12.5}{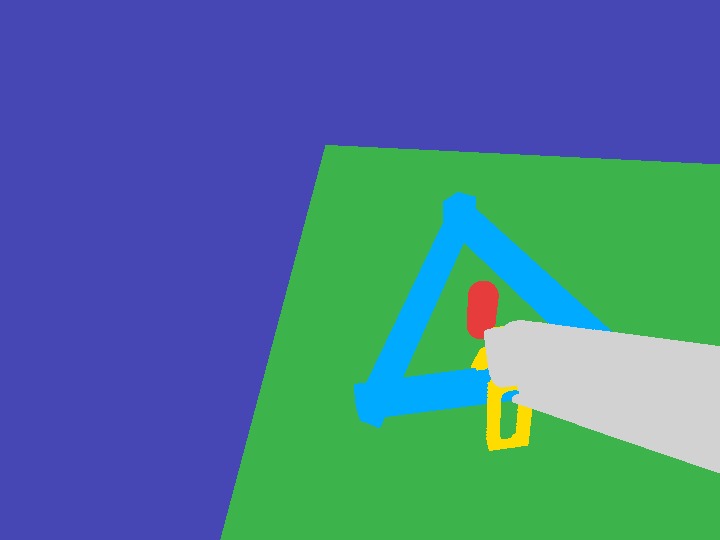}{labels}
\node[draw=archE, fill=white, rounded corners=1pt, anchor=north west, inner sep=1pt] at (165.3,-51) {%
  \begin{tikzpicture}[x=1mm,y=1mm]\archbullets{0,0}{14.3}{\textbf{LeRobot}\architem{stereo video}\architem{state, actions}\architem{depth, labels}}\end{tikzpicture}};
\archchain{153,-67}{%
  \archchip[d1]{0,0}{archE}{HDF5 rollout}\archchip[d2]{$(d1.east)+(3.5,0)$}{archE}{re-render, $N$ looks}\archchip[d3]{$(d2.east)+(3.5,0)$}{archE}{LeRobot}
  \foreach \a/\b in {d1/d2, d2/d3} \draw[-{Latex[length=1mm]}, archInk!70] (\a) -- (\b);}
\end{tikzpicture}}
\caption{Overall architecture of \ours{}, illustrating its five functional modules built around a shared model. Solid and dashed arrows denote the data-generation pipeline and closed-loop policy evaluation, respectively.}
\label{fig:overview}
\end{figure*}

Fig.~\ref{fig:overview} illustrates the architecture of SurgForge. Robots and scenes are modeled as a Newton model, which is advanced by rigid and deformable solvers. Tasks provide standardized learning interfaces, while the stereo endoscope generates diverse visual observations from simulation trajectories. These modules are functionally decoupled.

\subsection{Supported Robot Platforms}
SurgForge supports different robot platforms through MJCF and USD representations, with a common interface across the task, control, and learning layers. The same robot representation is compatible with both CPU-based MuJoCo and MuJoCo Warp, enabling consistent execution in both single-world and GPU-parallel settings. To evaluate the generality of the robot integration pipeline, SurgForge supports two surgical robotic systems with distinct configurations. The commercial Sentire Surgical System (C1000), developed by Cornerstone Robotics (CSR), serves as the primary platform in this study. The PSR of C1000 comprises four patient-side arms (PSAs) mounted on positioning columns and setup-joint assemblies. The system supports both three-arm and four-arm configurations, with the endoscope mountable on any arm. In this study, we use a four-arm configuration with three arms carrying wristed surgical instruments and the remaining arm carrying a stereo endoscope. The parallel mechanisms that realize the remote center of motion (RCM) are modeled through equality constraints that enforce the corresponding joint couplings. SurgForge also supports the open-source da Vinci Research Kit (dVRK)~\cite{dvrk}, configured with two patient-side manipulators (PSMs), each equipped with an instrument, and an endoscopic camera manipulator (ECM). Supporting both systems demonstrates the portability of the integration pipeline across different robotic platforms while maintaining a common simulation and learning interface.

\subsection{Physics Engine}
\label{sec:engine}

SurgForge is built with a modular architecture (Fig.~\ref{fig:overview}) with features of:

\emph{(1)~Unified model and state representation.}
Newton separates scene models, simulation states, and solver implementations. MuJoCo-Warp, VBD, and our custom MLS-MPM solver operate on shared Warp~\cite{warp2022} arrays, enabling heterogeneous physics within a common model. Its solver abstraction also allows new physics models to be integrated without modifying robot or task definitions.

\emph{(2)~GPU-parallel simulation.}
Newton supports replication of multiple scene instances within a single model. SurgForge advances these worlds concurrently using batched CUDA kernels and CUDA graph capture, while world indexing isolates inter-environment collisions. Zero-copy PyTorch views provide direct access to simulation states for large-scale policy training.

\emph{(3)~Consistent and portable execution.}
Newton runs both MuJoCo's CPU solver and MuJoCo Warp on the same model, so scripted data generation and parallel policy training share identical robot and scene definitions. Built on Python and Warp, it requires neither Omniverse nor an RTX GPU, and runs on both workstations and headless compute nodes.

\subsection{Deformable-Object Physics}

\begin{figure}[t]
\centering\setlength{\tabcolsep}{0.3mm}
\begin{tabular}{cccc}
\includegraphics[width=0.242\columnwidth]{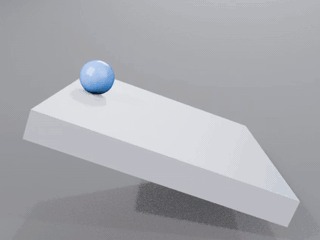} & \includegraphics[width=0.242\columnwidth]{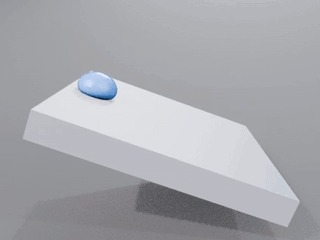} & \includegraphics[width=0.242\columnwidth]{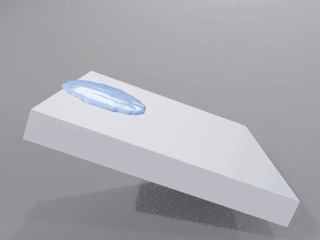} & \includegraphics[width=0.242\columnwidth]{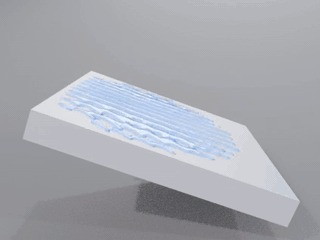} \\
\includegraphics[width=0.242\columnwidth]{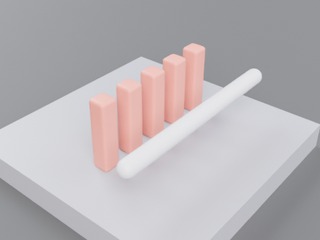} & \includegraphics[width=0.242\columnwidth]{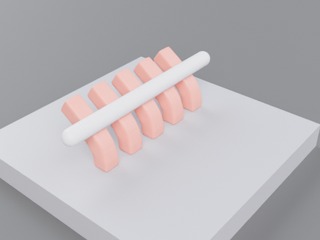} & \includegraphics[width=0.242\columnwidth]{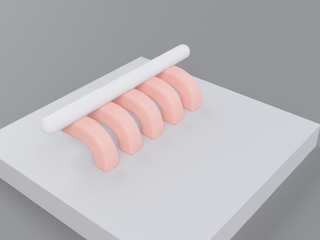} & \includegraphics[width=0.242\columnwidth]{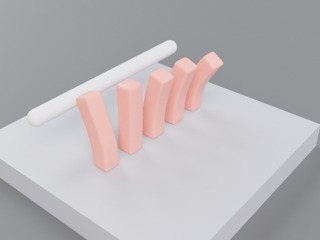} \\
\includegraphics[width=0.242\columnwidth]{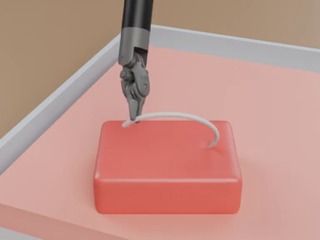} & \includegraphics[width=0.242\columnwidth]{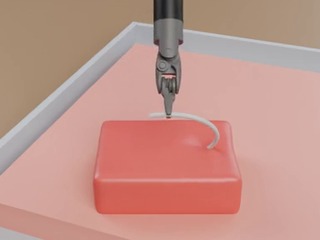} & \includegraphics[width=0.242\columnwidth]{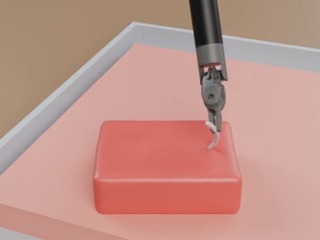} & \includegraphics[width=0.242\columnwidth]{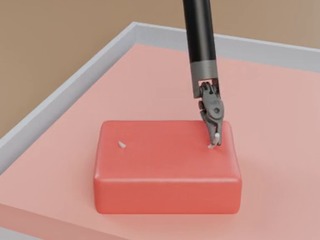} \\
\end{tabular}
\caption{MLS-MPM examples. Top: a water drop runs down a 20$^\circ$ plane. Middle: a moving rigid rod bends soft pillars. Bottom: needle driving, in which the needle indents the tissue and is turned along its arc.}
\label{fig:mpm}
\end{figure}

Newton provides several deformable-body solvers, including VBD~\cite{chen2024vbd}, projective dynamics, XPBD, and implicit MPM. We use VBD with self-contact for thin structures, including tissue flaps, gauze, and deformable vessels. For volumetric organs, however, existing tetrahedral and MPM solvers present limitations in handling large deformation and recoverable tissue behavior. We therefore implement a custom explicit MLS-MPM solver~\cite{hu2018mlsmpm} in Warp, integrated with Newton's collision infrastructure. The solver supports heterogeneous materials, including neo-Hookean tissue, fluids, and elastoplastic materials. Particles can be pinned or attached to instrument jaws, while instrument links interact with the grid through their convex hulls. To improve efficiency, we optimize collider queries through spatial restriction, contact caching, and asynchronous updates, while limiting computation to the active organ region. Its behavior is validated in seven analytical test scenes, including an Euler-Bernoulli cantilever and frictional stick-slip tests. Representative results are showcased in Fig.~\ref{fig:mpm}.

\subsection{Endoscope Rendering and Data Generation}
\label{sec:render}
\begin{figure}[tb]
\centering\scriptsize\setlength{\tabcolsep}{0.3mm}
\begin{tabular}{ccc}
\includegraphics[width=0.325\columnwidth]{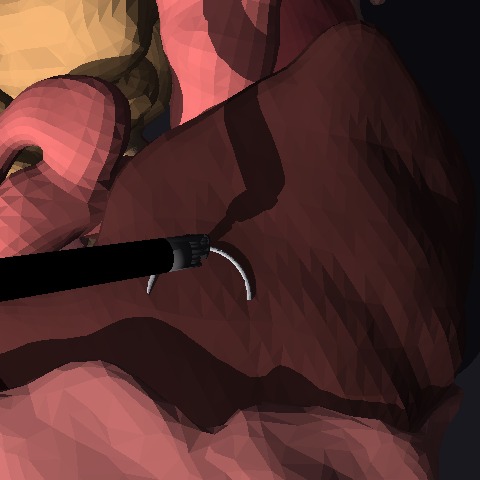} & \includegraphics[width=0.325\columnwidth]{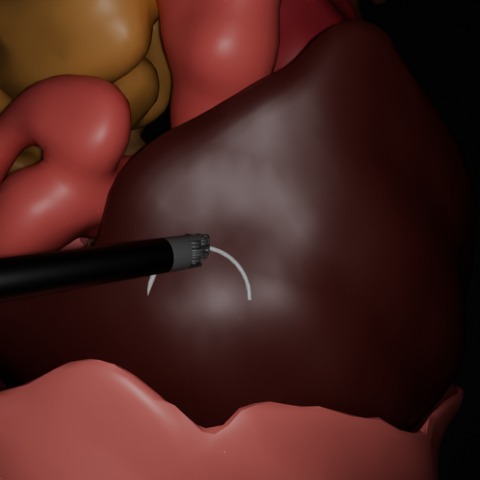} & \includegraphics[width=0.325\columnwidth]{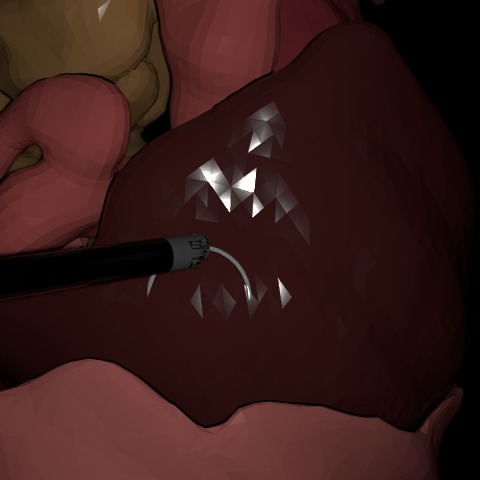} \\
Newton & Blender Cycles & ovrtx \\
\end{tabular}\\[0.6mm]
\begin{tabular}{cccc}
\includegraphics[width=0.242\columnwidth]{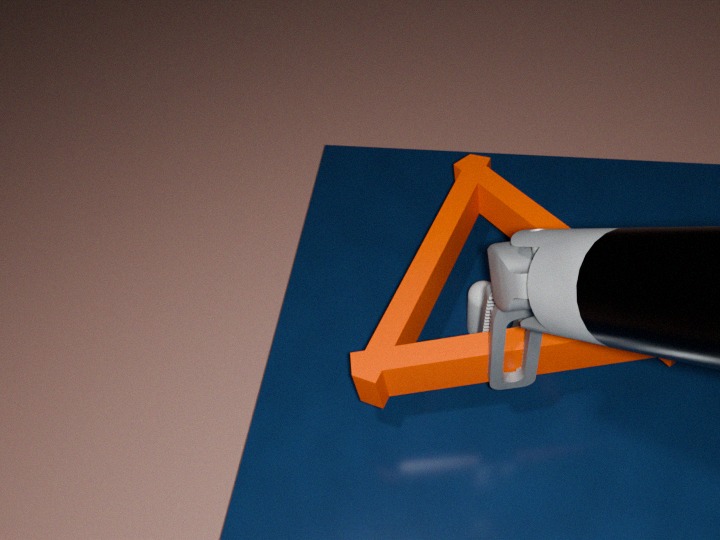} & \includegraphics[width=0.242\columnwidth]{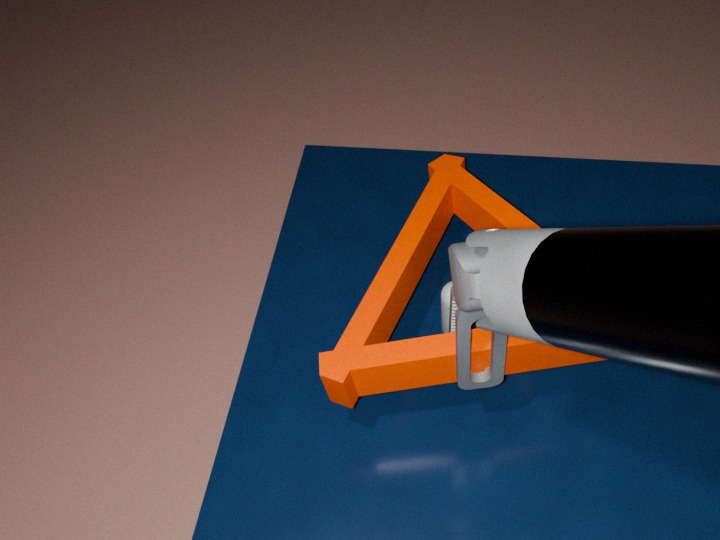} & \includegraphics[width=0.242\columnwidth]{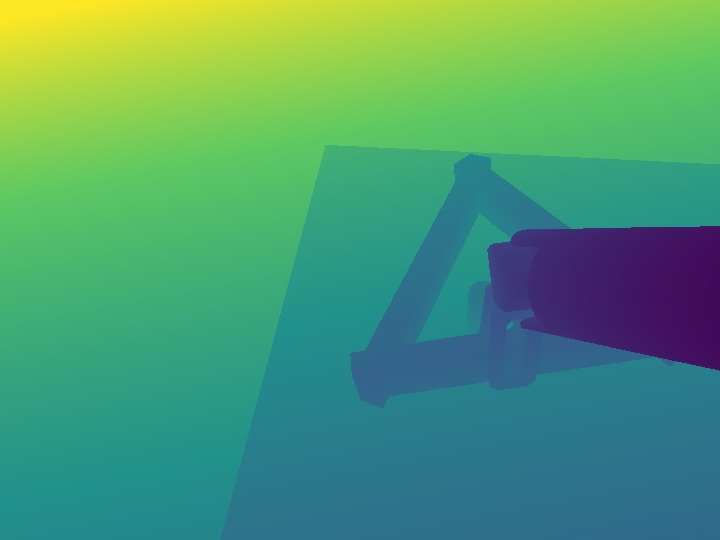} & \includegraphics[width=0.242\columnwidth]{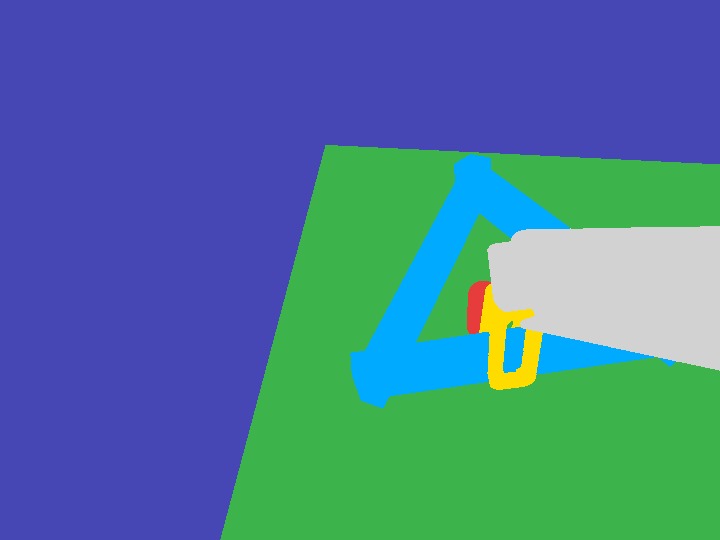} \\
Left eye & Right eye & Depth & Semantic labels \\
\includegraphics[width=0.242\columnwidth]{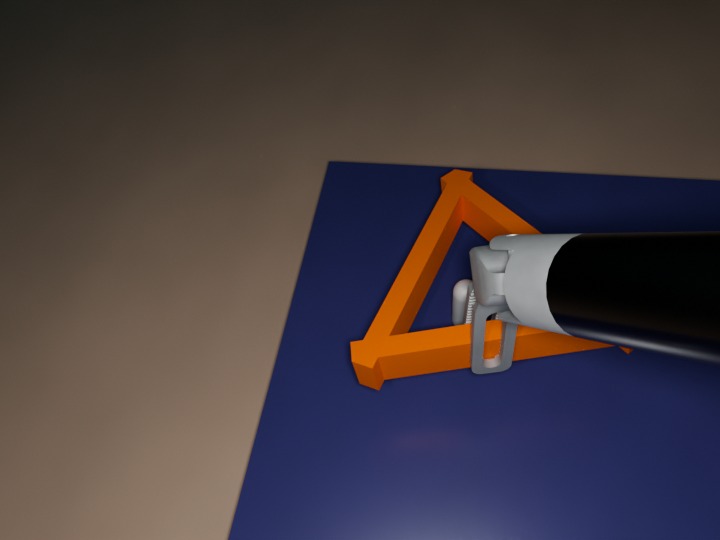} & \includegraphics[width=0.242\columnwidth]{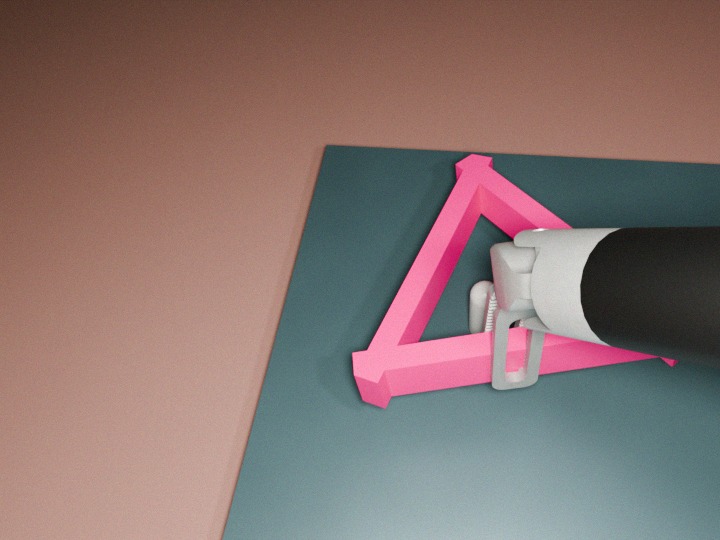} & \includegraphics[width=0.242\columnwidth]{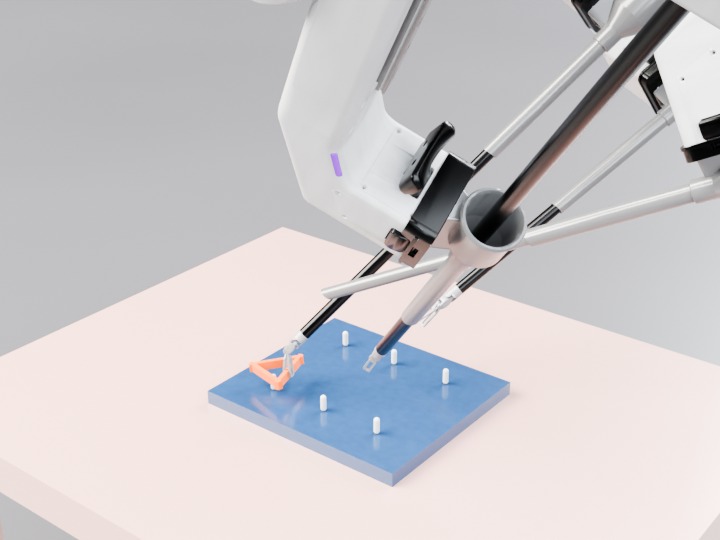} & \includegraphics[width=0.242\columnwidth]{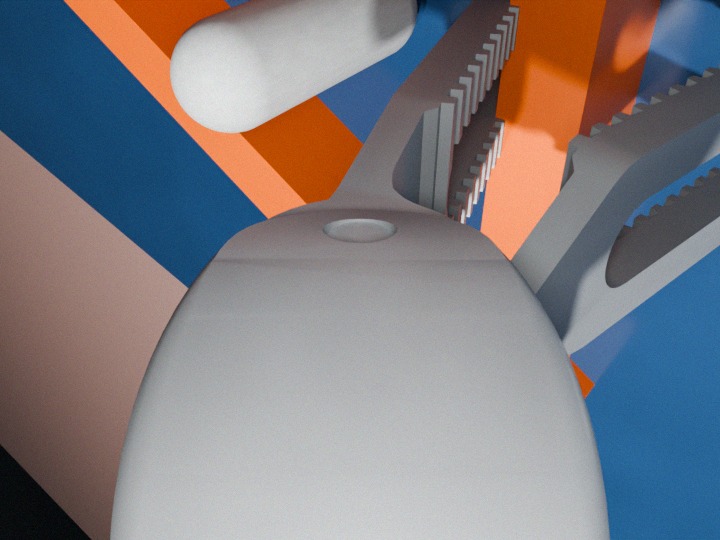} \\
Re-rendered look 1 & Re-rendered look 2 & External camera & Wrist camera \\
\end{tabular}
\caption{Top: Needle-handover frame through the three backends. Middle: Stereo pair, depth map, and semantic labels of peg-picking frame. Bottom: two randomized looks rendering, and external and wrist-mounted cameras.}
\label{fig:render}
\end{figure}

\ours ~models the stereo endoscope as a calibrated pinhole camera pair, with its baseline and field of view matched to the physical system. A unified rendering interface supports three backends with complementary capabilities: Newton's batched ray-tracing sensor for Gaussian splatting and multi-world rendering; Blender~\cite{blender} (Cycles and EEVEE) for physically based rendering and generation of depth and segmentation, and NVIDIA ovrtx for RTX-accelerated rendering with endoscope lighting. As illustrated in Fig.~\ref{fig:render}, dataset generation consists of three stages. First, rollouts are recorded from physical simulations, including full robot states and camera poses. Second, the recorded trajectories are re-rendered under randomized visual conditions, including materials, lighting, camera parameters, exposure, and sensor noise~\cite{tobin2017dr}. This process generates visual variations while preserving the underlying physical trajectories and associated annotations. Finally, the rendered observations and simulation data are exported in the LeRobot format, with modalities such as stereo images, robot states and actions, depth maps, and segmentation masks. By separating trajectory generation from rendering, \ours{} enables the same physical interactions to produce diverse visual datasets without rerunning the simulation, while retaining the information required for reproducible rendering.

\subsection{Robot Control and Learning}

Rigid-body dynamics and contact interactions are handled by \texttt{SolverMuJoCo}, with ten physics substeps per control step. The contact model incorporates torsional friction and elliptic friction cones to support stable grasping and manipulation of small surgical objects. \ours{} provides a unified control interface supporting both Cartesian-space scripted control and joint-space learning-based control. For scripted execution, desired tool-tip poses are converted into joint-space commands using damped least-squares inverse kinematics. Mimic-joint constraints are incorporated into the reduced Jacobian, while joint-limit-aware virtual fixtures enforce admissible motion. For reinforcement learning, normalized joint-space actions directly update servo targets subject to joint velocity and position limits. A contact-aware target update constrains target displacement relative to the current joint configuration, eliminating online inverse kinematics from the batched control loop. At the learning level, SurgForge provides standardized gym-like environment interfaces through \texttt{C1000Gym} and \texttt{DVRKGym}, exposing common reset, step, observation, reward, and termination functions across tasks. These interfaces support interactive policy execution and large-scale GPU-parallel training. Task instances can be replicated across thousands of simulation worlds, with zero-copy PyTorch access to simulation data through RSL-RL~\cite{rudin2022rsl}. The same interfaces also accommodate imitation learning and closed-loop evaluation.

\section{Task Suite}
\label{sec:tasks}

\ours{} provides diverse surgical manipulation tasks spanning rigid-object interaction and deformable-tissue manipulation; representative examples are shown in Fig.~\ref{fig:teaser}.

\textbf{Rigid-object manipulation.}
Representative tasks include grasping, object transfer, and coordinated instrument manipulation. Examples include \emph{needle pick}, where the robot lifts a randomly placed needle; \emph{peg transfer}, which involves bimanual block transfer between pegs; and \emph{vessel clip}, where one arm stabilizes a vessel while the other places a clip. The suite also includes \emph{needle handover}, involving needle retrieval from the liver with coordinated arm positioning, and \emph{RGB-only peg handover}, which evaluates image-based object localization and manipulation without privileged states.

\textbf{Deformable-object manipulation.}
Representative tasks cover tissue handling, deformation, and interactions with deformable surgical materials. These include \emph{tissue retraction} using a VBD tissue flap, \emph{liver touch} through indentation of a viscoelastic liver, and \emph{lung retraction} using an MLS-MPM lung model. More complex interactions are evaluated through \emph{needle driving} and \emph{needle insertion}, where a needle is driven along an arc through deformable tissue, including a pork model with a corresponding deformable 2DGS representation. Additional tasks include \emph{gauze pick} in the presence of flowing blood and the bimanual \emph{gauze fold} task on dVRK, which involves VBD-based gauze deformation and self-contact.

\section{Experiments}
Unless otherwise specified, experiments run on a single NVIDIA RTX~5080, with ten physics substeps per 60~Hz simulation frame. We evaluate task performance, scalability, and rendering quality using success rates, terminal tip errors, training time, and simulation throughput.

\subsection{Simulation Performance}
\label{sec:speed}

\textbf{Rigid-body simulation.}
Simulation throughput scales nearly linearly with the number of parallel worlds up to 512, beyond which GPU saturation limits further gains. At 16\,384 worlds, peak throughput reaches 907k frames/s for reach, 216k for peg pick, and 135k for needle pick. The lower throughput of grasping tasks reflects the additional cost of jaw--object contacts and compliant pads. Under PPO training, throughput retains 81--88\% of the corresponding simulation-only performance at 4\,096 worlds, reaching 411k frames/s for reach, 110k for needle pick, and 175k for peg pick. These results demonstrate that SurgForge sustains high-throughput rigid-body simulation while maintaining efficient GPU utilization during policy training.

\textbf{Deformable-body simulation.}
Single-world performance varies with task geometry, particle resolution, and solver configuration. The organ-manipulation tasks achieve 40--65 frames/s, while the more computationally demanding needle-driving task runs at 15 frames/s. VBD-based tissue retraction and gauze folding achieve 65 and 48 frames/s, respectively. These results demonstrate support for diverse deformable-body workloads with different computational requirements. For parallel MLS-MPM execution, each world maintains an independent grid block. On the 10-mm liver configuration, throughput increases from 277 frames/s in a single world to approximately 790 frames/s with 16 worlds, remaining nearly saturated up to 512 worlds (7.2M particles). Overall, batching substantially improves GPU utilization and enables efficient parallel simulation of deformable surgical scenes. Under fixed workloads, combining contact precomputation, bounded moving-hull queries, free-region simulation, and cached contact updates reduces frame time by 3.50$\times$ for lung retraction and 1.34$\times$ for liver touch, while preserving the resulting contact behavior.


\subsection{Endoscopic Data Generation}
SurgForge supports three rendering backends with different speed--fidelity trade-offs (Fig.~\ref{fig:render}). OVRTX enables fast previews, Newton provides closed-loop observations and Gaussian-splat rendering, and Blender generates photorealistic images with pixel-level annotations. Using EEVEE, Blender achieves approximately 15 annotated stereo frames/s at $480\times480$ per eye. Appearance parameters can be sampled once per episode and held fixed throughout the rollout. Stored trajectories can then be re-rendered under different lighting and material configurations, producing diverse visual observations without additional physics simulation. Across 1,024 worlds, Newton achieves 1,360 images/s at $64\times64$ and 330 images/s at $128\times128$. Rendered jaws unproject to within 0.3~mm of their meshes, and semantic labels achieve 99.92\% pixel agreement with Blender's Cycles object-index pass.
For a 240-frame lung recording, physics simulation takes approximately 1~min, endoscope rendering 2~min~58~s, and optional third-person rendering 2~min~16~s. Rendering dominates data-generation time, but can run concurrently with physics simulation due to the decoupled pipeline.

\subsection{Policy Development and Evaluation}
\label{sec:learning}

\subsubsection{Reinforcement Learning}
We train state-based PPO policies on three tasks (\textit{PSA reach}, \textit{needle pick}, and \textit{peg pick}) using a single C1000 PSA and evaluate them in held-out randomized worlds (Table~\ref{tab:ppo-results}). For needle picking, randomized wrist transmission raises grasp retention from 98.2\% to 99.8\% and lowers terminal tip error from 0.7 to 0.5~mm (one training seed per setting). The policy grasps the needle stably through physical frictional contact without artificial attachments, unlike the proximity-based grasp approximations in SurRoL~\cite{surol}. To evaluate system-level transfer, we deploy the trained policies unmodified in the full C1000 simulation model on the CPU backend instead of the MuJoCo-Warp backend used for training. All three tasks succeed in 20/20 trials, showing transfer across simulation backends and from a single PSA to the full robot. These results are from simulation-based validation only, without physical deployment on the C1000.

\begin{table}[t]
\centering
\caption{PPO results on the complete simulated C1000 system.}
\label{tab:ppo-results}
\footnotesize
\setlength{\tabcolsep}{2.5pt}
\begin{tabular}{lcccc}
\toprule
Task & Worlds & Train time & Sim. success & Complete system \\
\midrule
Reach & 4096 / 2048 & 1.5~min & 100\% & 20/20 \\
Needle pick & 4096 / 2048 & 51~min & 99.8\% & 20/20 \\
Peg pick & 4096 / 2048 & 36~min & 100\% & 20/20 \\
\bottomrule
\end{tabular}\\[0.5mm]
{\scriptsize Worlds: training / evaluation. Sim. success: held-out randomized worlds.}
\end{table}

\subsubsection{Imitation Learning}\label{sec:il}

\ours{} also enables policy training from scripted demonstrations and rendered observations. We train flow-matching policies~\cite{lipman2023flow} for needle picking and peg picking, each using 60 scripted simulation demonstrations with randomized appearances for 30k training steps. The policy combines CLIP ViT-B/32 visual and language features with proprioceptive features encoded by an MLP, which condition a DiT velocity network to generate $16$-step action chunks using $10$ Euler steps. The inputs comprise the left endoscope RGB image and a 10-D proprioceptive state consisting of the camera-frame tool position, 6D rotation, and jaw opening. On the C1000, the policies achieve success rates of 76.3\% over 100 needle-picking trials and 78\% over 50 peg-picking trials under randomized initial conditions and appearances (Fig.~\ref{fig:sim-rollouts}(a)). These experiments validate the demonstration-to-deployment pipeline rather than optimize policy performance.

\subsubsection{Code-as-Policies}

\begin{figure}[t]
\centering
\setlength{\tabcolsep}{0.3mm}
\resizebox{\columnwidth}{!}{%
\begin{tabular}{cccc}
\multicolumn{4}{c}{\tikz[baseline=-0.6ex]\draw[-{Stealth[length=1.6mm]},semithick] (0,0) -- node[fill=white,inner sep=1pt,font=\scriptsize]{Time} (\dimexpr0.968\columnwidth+1.8mm\relax,0);} \\[-0.5mm]
\includegraphics[width=0.3\columnwidth]{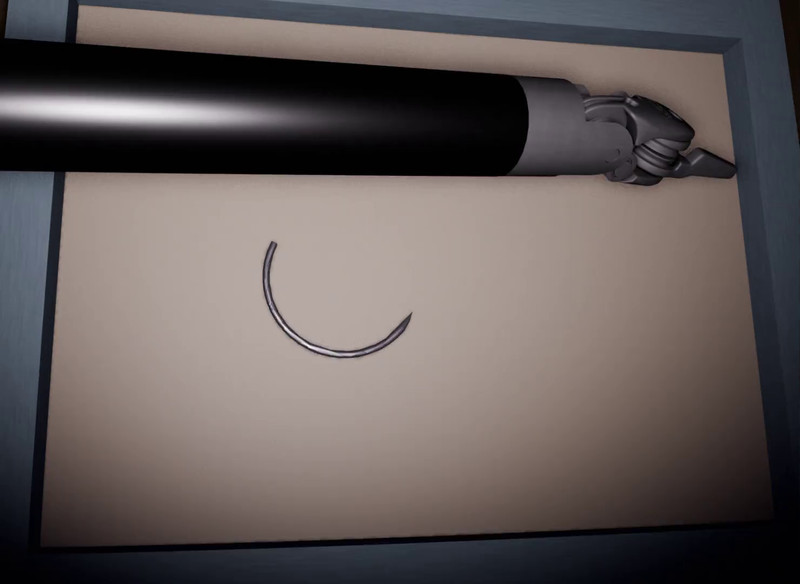} &
\includegraphics[width=0.3\columnwidth]{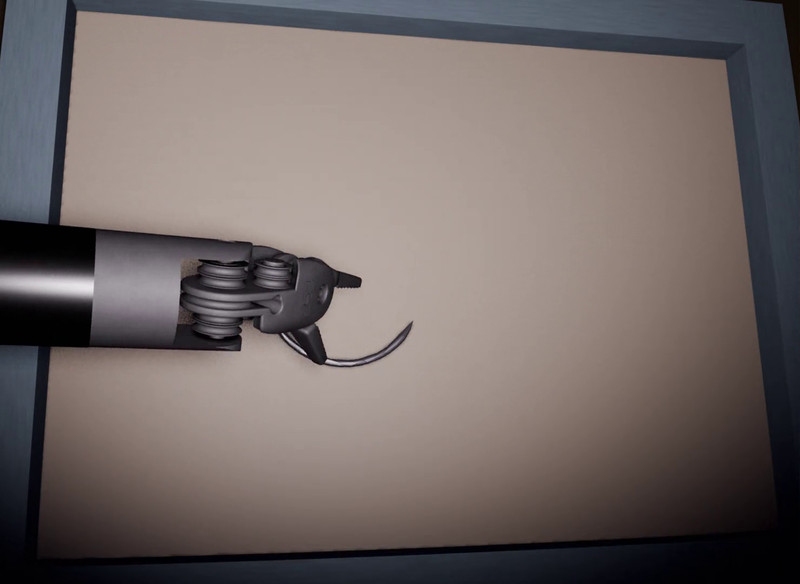} &
\includegraphics[width=0.3\columnwidth]{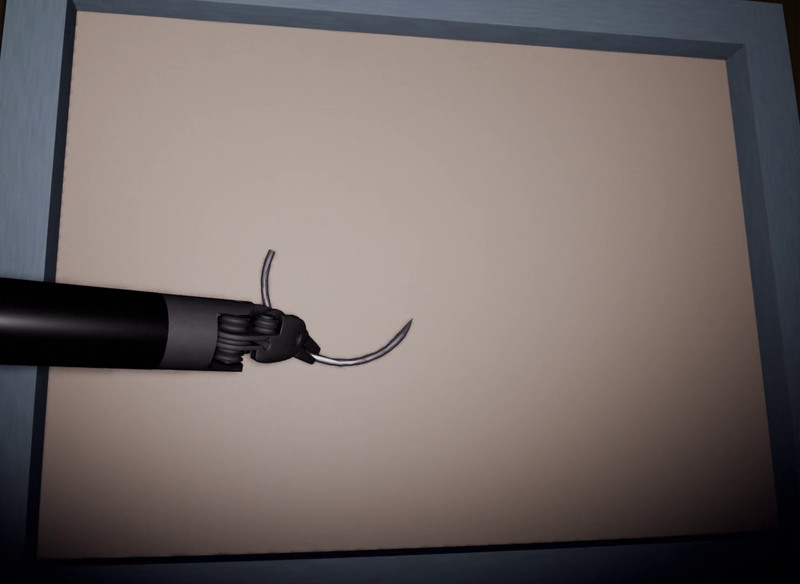} &
\includegraphics[width=0.3\columnwidth]{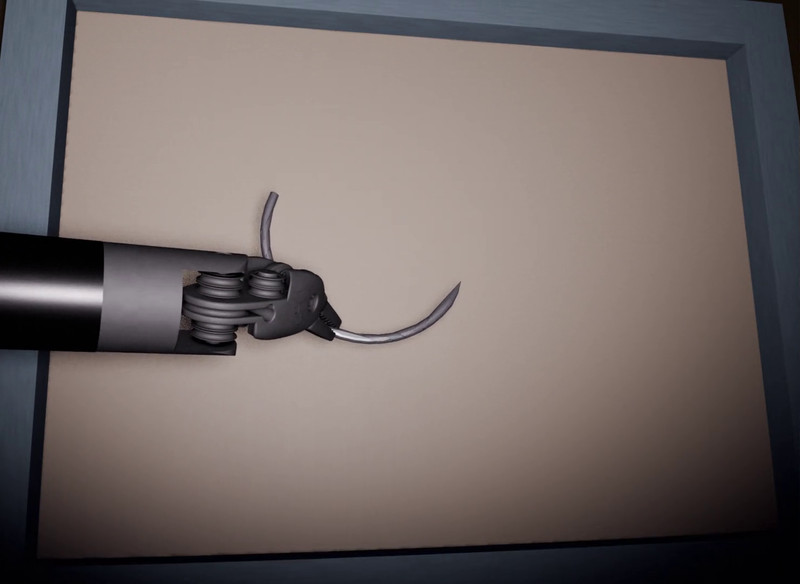} \\
\includegraphics[width=0.3\columnwidth]{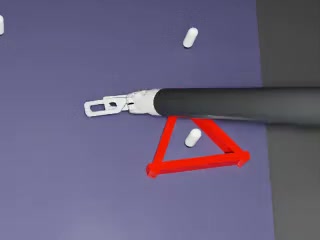} &
\includegraphics[width=0.3\columnwidth]{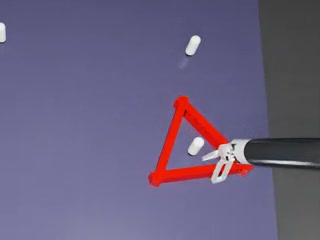} &
\includegraphics[width=0.3\columnwidth]{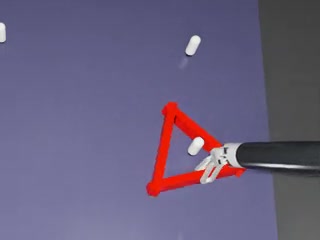} &
\includegraphics[width=0.3\columnwidth]{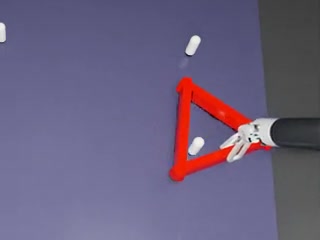} \\
\multicolumn{4}{c}{\footnotesize (a) Imitation learning} \\[1mm]
\includegraphics[width=0.3\columnwidth, trim=0 50 0 70, clip]{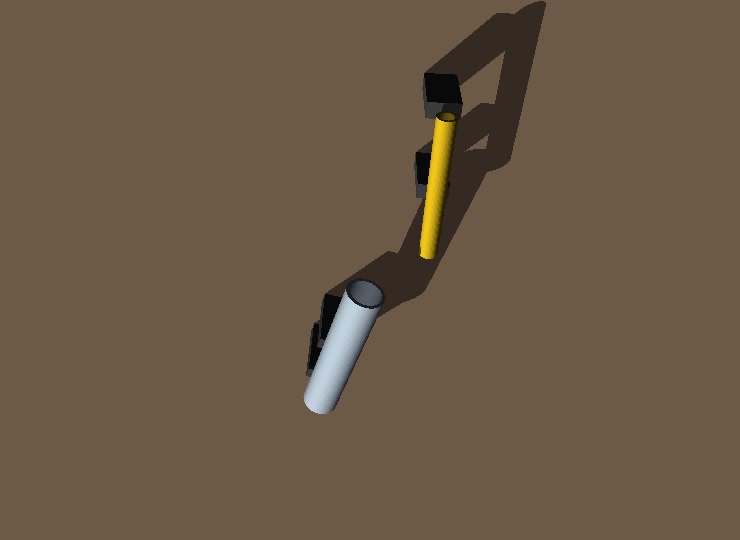} & \includegraphics[width=0.3\columnwidth, trim=0 50 0 70, clip]{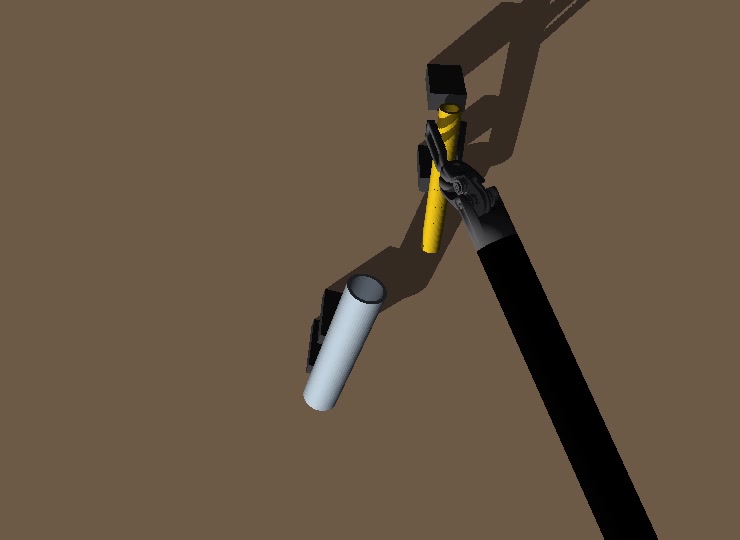} & \includegraphics[width=0.3\columnwidth, trim=0 50 0 70, clip]{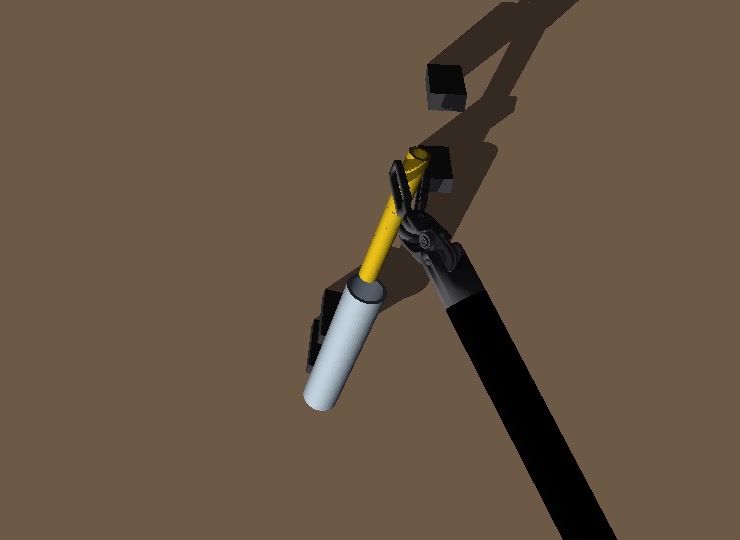} & \includegraphics[width=0.3\columnwidth, trim=0 50 0 70, clip]{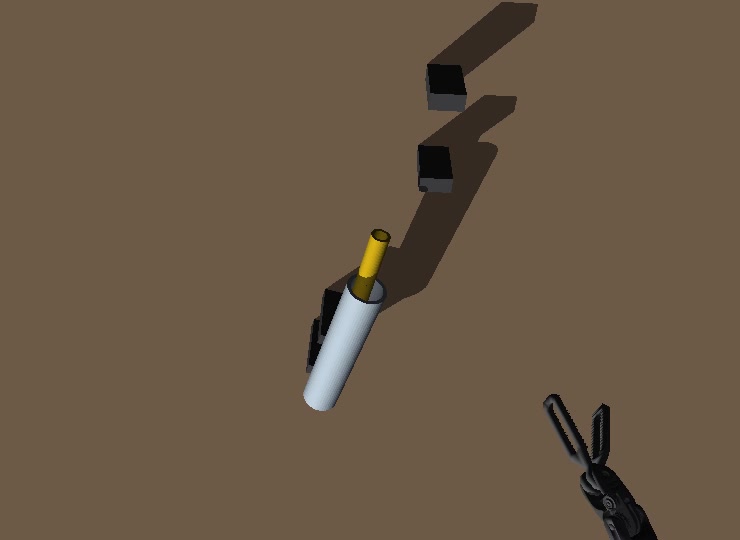} \\
\includegraphics[width=0.3\columnwidth, trim=0 50 0 70, clip]{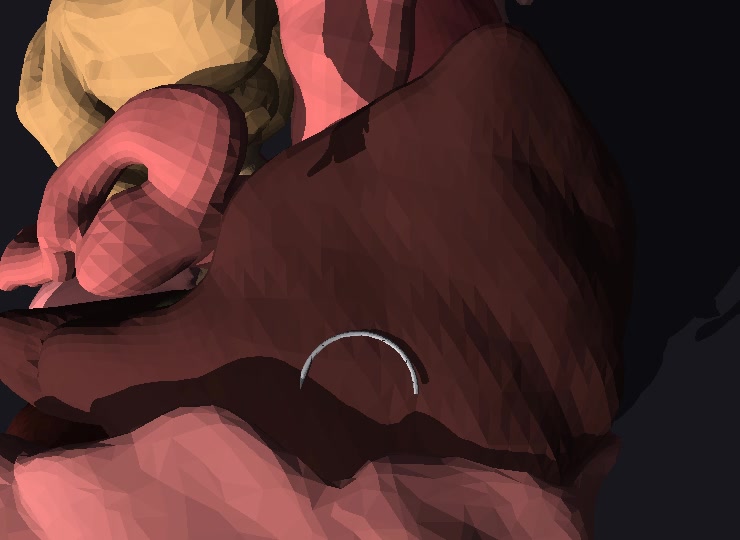} & \includegraphics[width=0.3\columnwidth, trim=0 50 0 70, clip]{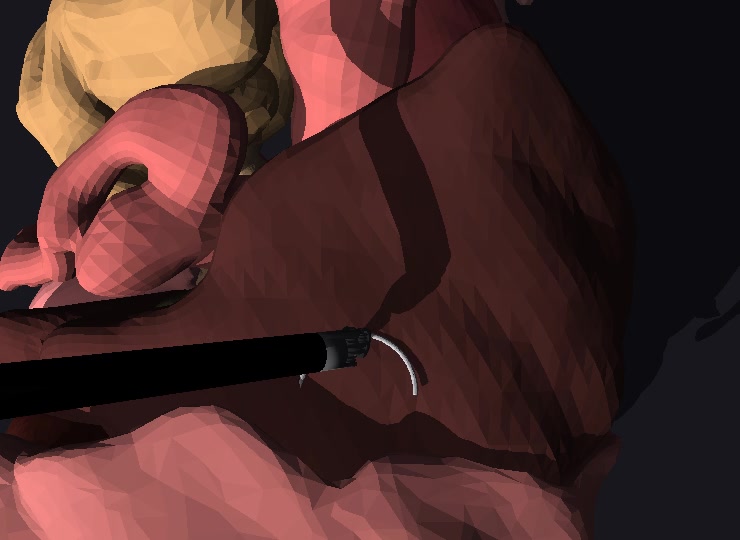} & \includegraphics[width=0.3\columnwidth, trim=0 50 0 70, clip]{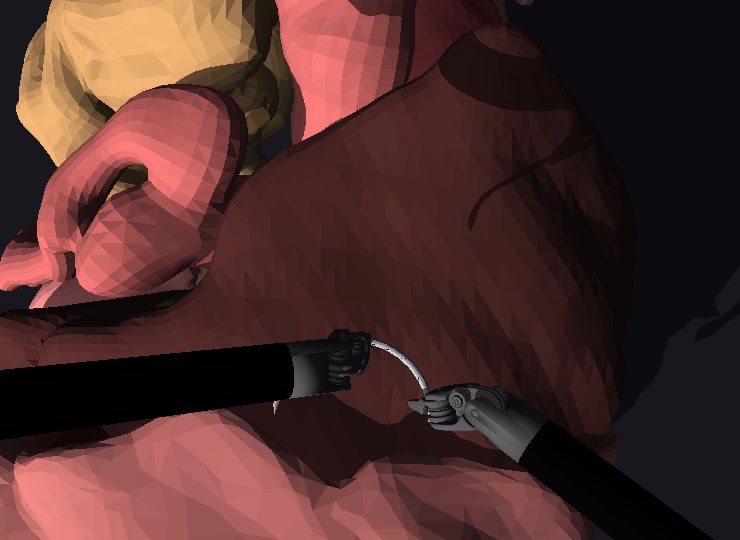} & \includegraphics[width=0.3\columnwidth, trim=0 50 0 70, clip]{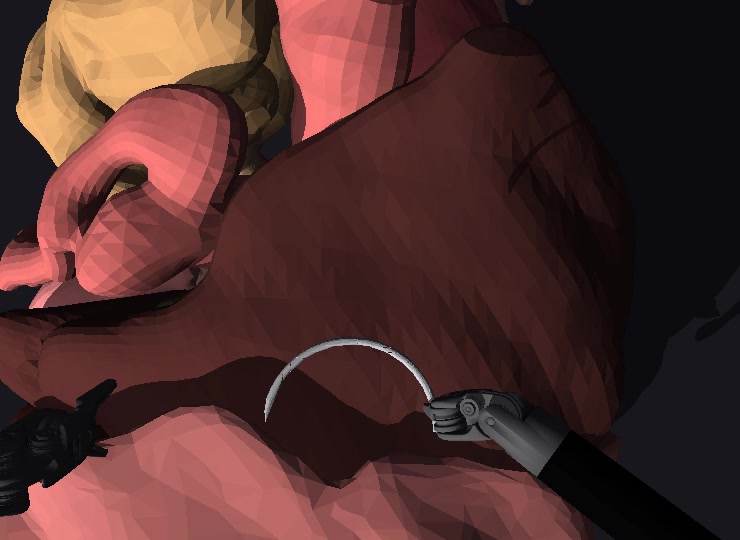} \\
\multicolumn{4}{c}{\footnotesize (b) Code-as-policies} \\[0.5mm]
\end{tabular}%
}
\caption{(a)~Imitation learning: closed-loop evaluation of flow-matching policies. Top: needle pick; bottom: peg pick. (b)~Code-as-policies: agent-written policies on held-out seeds. Top: shunt insertion; bottom: needle handover.}
\label{fig:sim-rollouts}
\label{fig:il-peg}
\label{fig:cap}
\end{figure}

\ours{} also supports agentic surgical robotics research by enabling coding agents to generate and refine executable robot policies~\cite{liang2023cap,xiao2026enpire}. Given a task description and access to the simulated C1000 interface for Cartesian motion, jaw control, and visual feedback, agents iteratively refine policies, without privileged access to object states. We evaluate this capability on four tasks using ten held-out seeds. For needle picking, the task description alone is sufficient to achieve 10/10 success. As shown in Fig.~\ref{fig:sim-rollouts}(b), needle handover requires additional guidance, improving from 0/10 without human demonstrations to 8/10 with one demonstration and 10/10 after task-description refinement. Shunt insertion under vessel perturbations achieves 10/10 with one demonstration, while peg transfer improves from 8/10 with outcome-only feedback to 10/10 with full verifier feedback. These results demonstrate the use of \ours{} as a closed-loop testbed for agent-driven policy synthesis.

\begin{figure}[t]
\centering
\tikz[baseline=-0.6ex]\draw[-{Stealth[length=1.6mm]},semithick] (0,0) -- node[fill=white,inner sep=1pt,font=\scriptsize]{Time} (\columnwidth,0);\\[0.5mm]
\includegraphics[width=\columnwidth]{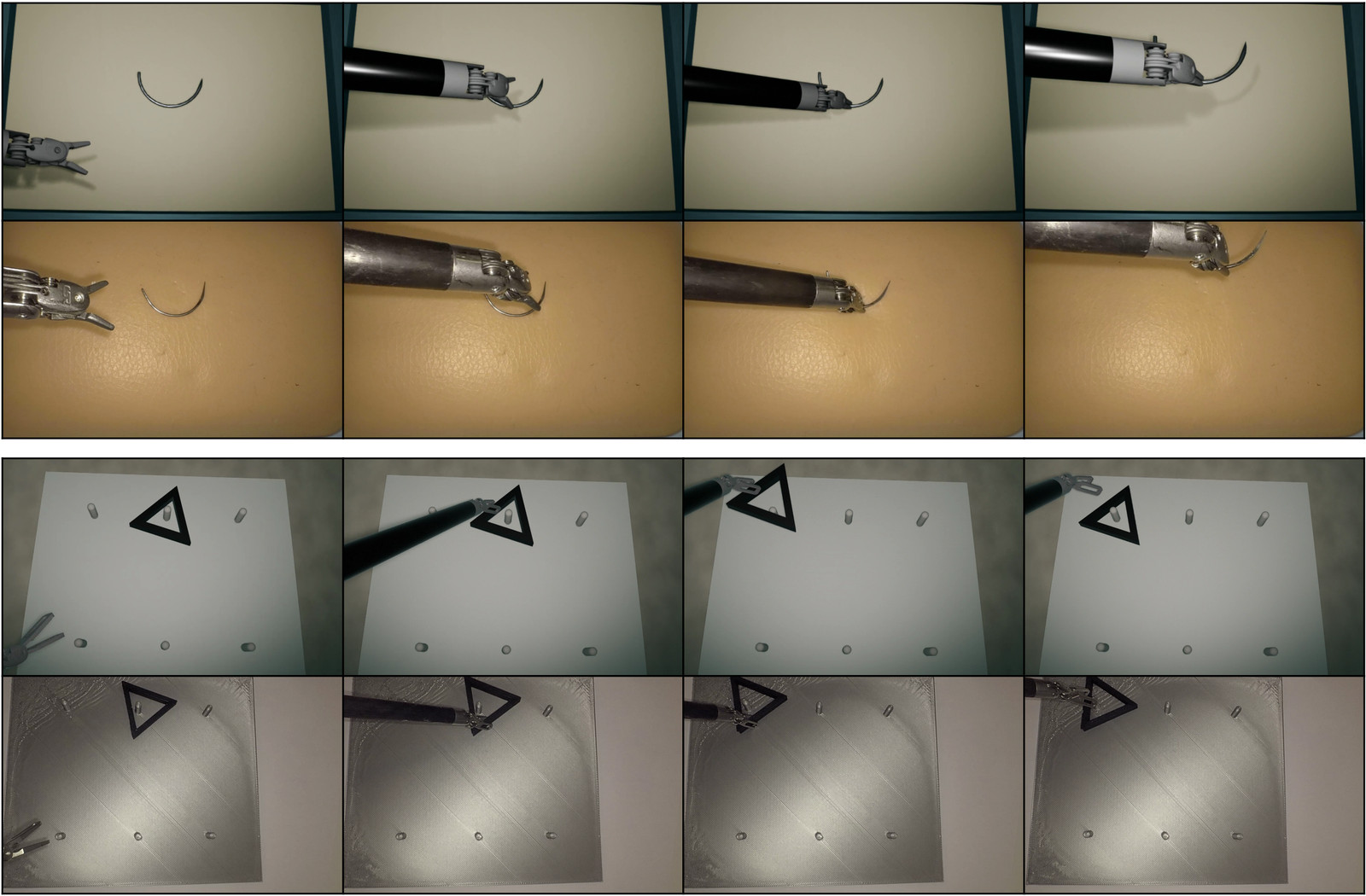}
\caption{Zero-shot sim-to-real transfer for needle picking and peg transfer. Top: synthetic demonstrations; bottom: real-world deployment.}
\label{fig:sim2real}
\end{figure}
\subsection{Real-World Evaluation}

We evaluate zero-shot sim-to-real transfer on the physical CSR C1000 using task-specific policies trained exclusively on 100 successful scripted simulation trajectories. Object configurations (needle or peg) and initial instrument poses are randomized, with each trajectory rendered under two randomized appearance configurations using the calibrated endoscope model. The policies share the architecture and inputs described in Sec.~\ref{sec:il} and are trained for 30k steps using AdamW (batch size 128, learning rate $2\times10^{-4}$, cosine schedule), without real-world fine-tuning. During evaluation, the endoscope configuration is fixed to the training setup, while object and initial instrument poses are randomized. Success requires lifting the needle at least 2~cm above the pad or transferring the peg from its initial slot to another. Across 20 trials per task (Fig.~\ref{fig:sim2real}), the policies achieve success rates of 60\% for needle picking and 30\% for peg transfer, with failures primarily due to missed grasps and object slips. These results demonstrate direct zero-shot sim-to-real transfer using exclusively \ours{}-generated data, without real-world demonstrations or task-specific tuning.

\section{Conclusion}

We presented \textbf{\ours}, a GPU-accelerated simulation and synthetic-data infrastructure for surgical robot research. By integrating heterogeneous physics solvers, scalable parallel execution, and decoupled visual rendering, \textbf{\ours} unifies physical interaction simulation, large-scale experience generation, and reusable visual data production. Beyond accelerating simulation, it provides an extensible foundation for developing and evaluating learning-based surgical robotic systems. While the current results demonstrate its versatility and scalability, systematic characterization of the sim-to-real gap across dynamics, perception, and control remains future work. Broader policy evaluations will further advance \textit{\ours} toward a more comprehensive infrastructure for autonomous surgical robotics.

\bibliographystyle{IEEEtran}
\bibliography{ref}

\end{document}